\documentclass[10pt,twocolumn,letterpaper]{article}

\usepackage[pagenumbers]{cvpr}

\usepackage{graphicx}
\usepackage{amsmath}
\usepackage{amssymb}
\usepackage{booktabs}
\usepackage{siunitx}
\usepackage{soul}
\usepackage{caption}
\usepackage{multirow}
\usepackage{pifont}
\usepackage{array}
\usepackage{xspace}

\usepackage[utf8]{inputenc}
\usepackage[T1]{fontenc}
\usepackage{booktabs}
\usepackage{amsfonts}
\usepackage{nicefrac}
\usepackage{microtype}
\usepackage{float}
\usepackage{colortbl}
\usepackage{graphicx}
\usepackage{dsfont}
\usepackage{amsmath,amssymb}
\usepackage{makecell}
\usepackage{wrapfig}
\usepackage{multirow}
\usepackage{pifont}
\usepackage{lipsum}
\usepackage{rotating}
\usepackage{bm}
\usepackage{adjustbox}
\usepackage{caption}
\usepackage{subcaption}
\usepackage{amsmath}
\usepackage{siunitx}
\usepackage{algorithm}
\usepackage{algpseudocode}
\usepackage[utf8]{inputenc}
\usepackage[T1]{fontenc}
\usepackage{amsmath,amssymb}
\usepackage{algorithmicx}
\usepackage{url}
\usepackage[dvipsnames]{xcolor}

\definecolor{cvprblue}{rgb}{0.21,0.49,0.74}
\definecolor{cvprblue}{rgb}{0.21,0.49,0.74}
\usepackage[pagebackref,breaklinks,colorlinks,allcolors=cvprblue]{hyperref}
\definecolor{voencblue}{rgb}{0.69,0.87,0.94}
\definecolor{mecgreen}{rgb}{0.84,0.91,0.83}
\definecolor{mecyellow}{rgb}{1,0.95,0.8}

\renewcommand{\paragraph}[1]{\vspace{1mm}\noindent\textbf{#1}}

\newcommand{\bb}{b}

\newcommand{\bx}{x}

\newcommand{\bc}{c}

\newcommand{\mcH}{\mathcal{H}}

\newcommand{\mcL}{\mathcal{L}}

\usepackage[normalem]{ulem}

\definecolor{cbA}{HTML}{D32F2F}
\definecolor{cbB}{HTML}{0277BD}
\definecolor{cbC}{HTML}{B26A00}
\definecolor{cbD}{HTML}{00873E}
\definecolor{cbE}{HTML}{E05A00}
\definecolor{cbF}{HTML}{7B2FBF}
\newcommand{\cba}[1]{\textcolor{cbA}{\textbf{#1}}}
\newcommand{\cbb}[1]{\textcolor{cbB}{\textbf{#1}}}
\newcommand{\cbc}[1]{\textcolor{cbC}{\textbf{#1}}}
\newcommand{\cbd}[1]{\textcolor{cbD}{\textbf{#1}}}
\newcommand{\cbe}[1]{\textcolor{cbE}{\textbf{#1}}}
\newcommand{\cbf}[1]{\textcolor{cbF}{\textbf{#1}}}

\usepackage{xspace}
\makeatletter
\DeclareRobustCommand\onedot{\futurelet\@let@token\@onedot}
\def\@onedot{\ifx\@let@token.\else.\null\fi\xspace}

\makeatother

\usepackage[capitalize]{cleveref}
\crefname{figure}{Fig.}{Figs.}
\Crefname{figure}{Figure}{Figures}
\crefname{section}{Sec.}{Secs.}
\Crefname{section}{Section}{Sections}
\crefname{table}{Tab.}{Tabs.}
\Crefname{table}{Table}{Tables}

\makeatletter
\g@addto@macro\normalsize{%
  \setlength\abovedisplayskip{5pt plus 2pt minus 1pt}%
  \setlength\belowdisplayskip{5pt plus 2pt minus 1pt}%
  \setlength\abovedisplayshortskip{1pt plus 2pt}%
  \setlength\belowdisplayshortskip{3pt plus 2pt minus 1pt}}
\makeatother
\def\confName{CVPR}
\def\confYear{2027}

\newcommand{\taskname}{Concept Bottleneck Multimodal LLM\xspace}
\newcommand{\taskshortname}{CBMLLM\xspace}

\newcommand{\cmark}{\textcolor{green!70!black}{\ding{51}}}
\newcommand{\xmark}{\textcolor{red!80!black}{\ding{55}}}

\newif\ifsupponly
\supponlyfalse

\title{\taskname}

\author{
Balaji Darur\textsuperscript{1} \quad
Kabir Jamadar\textsuperscript{1} \quad
Sanjoy Chowdhury\textsuperscript{2} \quad
Ponnurangam Kumaraguru\textsuperscript{1}\\[2pt]
\textsuperscript{1}IIIT Hyderabad \qquad
\textsuperscript{2}University of Maryland, College Park\\[3pt]
{\tt\small lakshmipathi.balaji@research.iiit.ac.in \quad kabir.swish@gmail.com}\\
{\tt\small sanjoyc@umd.edu \quad pk.guru@iiit.ac.in}
}

\hypersetup{
  pdftitle={Concept Bottleneck Multimodal LLM},
  pdfauthor={Balaji Darur; Kabir Jamadar; Sanjoy Chowdhury; Ponnurangam Kumaraguru}
}

\begin{document}

\ifsupponly
\makeatletter\immediate\write\@auxout{\string\@input{sections/main_paper_numbers.tex}}\makeatother
\setcounter{figure}{2}
\setcounter{table}{6}
\setcounter{equation}{8}
\else

\maketitle

\begin{abstract}
Multimodal LLMs can now ground their captions: every object they mention arrives with a segmentation mask showing where the model looked.
What the model recognised stays hidden.
The mask answers \emph{where} and the words answer \emph{what}, and nothing in these architectures requires the two to come from the same place.
Concept Bottleneck Models make a prediction readable by routing it through inspectable concepts, but they have been confined to classification over a vocabulary fixed before training.
We present \textbf{\taskshortname}, a concept bottleneck architecture for grounded captioning that ties the two together.
The model learns a concept token for each object it finds in the image and uses every token twice: a spatial decoder turns it into a box and a mask, and the caption for that object is written from the same token.
What locates an object is therefore what describes it, and each described object can be inspected, and intervened on, through the concept behind it.
We evaluate \taskshortname on four tasks across six benchmarks, covering grounded conversation generation, multi-referring expression segmentation, region captioning and visual question answering, and it improves over prior grounded MLLMs on all of them; on grounded conversation generation it raises mask recall by 16.6 points over GLaMM at comparable caption quality. We further introduce \textbf{VL-Assoc}, an annotation-free metric using an MLLM judge to test whether a model's own links between the objects it segments and the words it writes hold up under independent inspection.
Our project blog is \href{https://balajidarur.github.io/research-posts/2026/12/04/cbmllm-cvpr-2027.html}{here}.
\end{abstract}

\vspace{-2mm}
\section{Introduction}
\label{sec:intro}

Multimodal large language models (MLLMs) describe images fluently and answer detailed questions about them~\citep{liu2024improved, Qwen2.5-VL, li2023blip}.
Given the photograph in \cref{fig:Teaser} (a puppy on a lawn, a frisbee and a basket beside it), an MLLM may describe the scene accurately, but only as plain text, with no indication of which parts of the image produced it (\cref{fig:Teaser}(A)).
Grounded captioning also attaches a box or a segmentation mask to each object as it is named~\citep{peng2023kosmos, chen2023shikra, you2023ferret, yuan2025sa2va}, showing \emph{where} the model was looking while it wrote each word (\cref{fig:Teaser}(B)).\looseness=-1

\begin{figure}[t]
  \centering
  \includegraphics[width=\columnwidth]{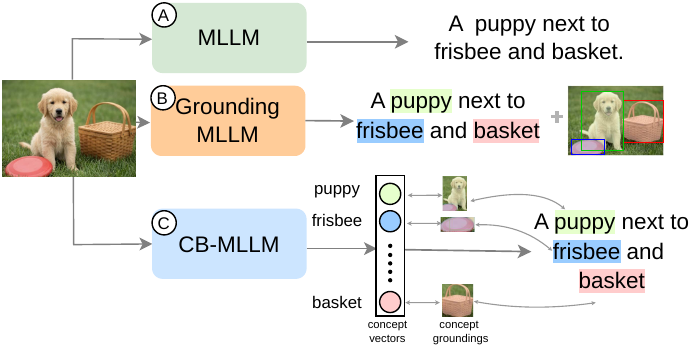}
  \caption{\textbf{Captioning paradigms.} (A)~Standard captioning returns a description as text alone. (B)~Grounded captioning also returns a region for each object it names.
  (C)~\taskshortname additionally links each object mention to the concept token it is written from, and the mask predicted by that token gives its region.
  }
  \label{fig:Teaser}
  \vspace{-2mm}
\end{figure}

Yet grounding tells us more about the \emph{where} than the \emph{what}.
Grounded MLLMs usually localise through a dedicated pathway introduced by LISA~\citep{lai2024lisa}: a special \texttt{<SEG>} token whose hidden state is passed to an external segmentation decoder~\citep{kirillov2023segment}, a design much of the grounded captioning literature has followed~\citep{rasheed2024glamm}.
Caption and mask then travel along two routes that meet only in the hidden states, and nothing requires the features behind a mask to be the ones used to describe that object.
A frisbee and a basket are likely beside a puppy on a lawn, a regularity a model can pick up from its training data.
Was \textit{frisbee} detected as a coherent visual concept, or largely inferred from language priors~\citep{agrawal2018dont, yuksekgonul2023aro}?
Without the concepts behind the words, a reader has little way to check what the description rests on.\looseness=-1

Post-hoc analyses recover part of this~\citep{parekh2024coxlmm, lou2025saev}, but the model itself does not report which visual concepts it used while captioning.
Concept Bottleneck Models (CBMs)~\citep{koh2020concept} address this directly: an input $\bx$ is first mapped to human-interpretable concepts $\bc$, which alone determine the output $y$ (\cref{fig:Teaser}(C)).
The model is thus \emph{interpretable}, as its active concepts can be examined directly, and \emph{intervenable}, as editing a concept changes the output.
CBMs, however, are usually applied to simple images of a single object, such as a bird, with attribute concepts such as \textit{a long beak} drawn from a vocabulary fixed before training, and these concepts rarely point back at the image region that supports them.
Following recent object-centric work~\citep{steinmann2025object}, we instead take a concept to be a \emph{slot} for an object in the image; rather than carrying a name fixed in advance, each concept is inspected through the mask it predicts. Our scenes hold many objects at once, each of which the model has to locate and then describe.
The wider gap is the task itself: CBMs have largely stayed within classification, and captioning through a bottleneck whose concepts are first grounded and then used to write has not been explored, so these two dimensions of transparency have yet to meet in a single system.\looseness=-1

In cognitive science, linking what is seen to what is said is called the \emph{binding problem}~\citep{treisman1996binding}; we address the part where one representation must both locate and describe an object.

To the best of our knowledge, \textbf{\taskshortname} (Concept Bottleneck Multimodal LLM) is the first grounded captioning model to bind the grounding of an object and its caption to a single shared representation.
We place $K$ learnable \emph{concept tokens} after the task prompt and the visual tokens, where causal attention shapes each into an object-centric representation conditioned on both (coloured nodes in \cref{fig:Teaser}(C)). Each token attends to the whole image and can draw on context from the entire scene, but training ties it to a single object. The same tokens serve both streams: a spatial decoder grounds each one with a box and a mask, and the caption for an object is written from the very token that grounds it. Because the mask and the words share one token, a reader can check each mention against the region it was written from, and changing a concept changes the description of its object while leaving the other mentions largely intact.\looseness=-1 

One concept thus answers both \emph{where} the object is and \emph{what} it should be called: zeroing a concept's activation drops its object from the caption while every other mention keeps its wording (see supplement).\looseness=-1

Beyond task accuracy, we ask how strongly a model's active concepts are associated with the objects it describes.
We therefore introduce \textbf{VL-Assoc}, a visual-linguistic association metric that needs no ground-truth annotations and, to the best of our knowledge, is the first to use a VLM judge for grounded captioning. Our contributions are:
\begin{itemize}
    \setlength{\itemsep}{1pt}
    \setlength{\parskip}{0pt}
    \item We introduce \taskshortname, a concept bottleneck architecture for grounded captioning in MLLMs, in which one set of concept tokens is grounded in the image and then used to write the caption of each object, bringing spatial grounding and concept interpretability together in a single model.
    \item We design a joint training procedure that uses Hungarian matching to bind concepts, spatial groundings, and object captions to one another, so that the concept driving an object caption is the same one localised in the image.
    \item We evaluate \taskshortname across four tasks, and report thorough ablations that isolate the contribution of each pre-training stage and each architectural design decision.\looseness=-1\looseness=-1
    \item We propose VL-Assoc, a chance-corrected and annotation-free metric that puts an independent MLLM judge in front of each segmented object and asks whether the description the model attached to it is the right one, and use it to compare grounded MLLMs.
\end{itemize}

\vspace{-2mm}
\section{Related Work}
\label{sec:related}

\paragraph{Grounded visual understanding in MLLMs.}
Modern MLLMs~\citep{liu2024improved, Qwen2.5-VL, li2023blip} pair a pretrained vision encoder~\citep{radford2021clip} with a large language model, but have no built-in mechanism for spatial grounding.
Box-level grounding represents locations as discrete vocabulary tokens~\citep{peng2023kosmos}, plain text coordinates~\citep{chen2023shikra}, hybrid discrete-continuous region representations~\citep{you2023ferret}, or points~\citep{deitke2024molmo}.
Pixel-level approaches instead decode a learned \texttt{<SEG>} token through a SAM-family segmentation decoder~\citep{kirillov2023segment}, a design introduced by LISA~\citep{lai2024lisa} and carried forward to interleaved per-object masks by GLaMM~\citep{rasheed2024glamm} and to video by Sa2VA~\citep{yuan2025sa2va}.
GroundHOG~\citep{zhang2024groundhog} instead converts class-agnostic mask proposals into visual tokens and grounds a phrase by retrieving its matching masks, and Ground-V~\citep{zong2025ground} addresses their failure modes in multi-granular settings through targeted data curation.\looseness=-1

In all these designs, the region is attached to a phrase after it is written: location tokens or coordinates follow the span \citep{peng2023kosmos,chen2023shikra}, a \texttt{<SEG>} token that follows it is decoded into a mask \citep{lai2024lisa, rasheed2024glamm,yuan2025sa2va}, or a query summed from the output embeddings of its delimiting tokens retrieves object masks \citep{zhang2024groundhog}. The grounding can therefore depend on the words, but the words come from the ordinary language-model head, not from the representation the mask is decoded from.\looseness=-1

We use one token per concept for both, so the representation decoded into a mask also generates the object mention: where an object is and what it is called are read from the same concept, not linked after the fact. 
Grounded captioning is usually evaluated with mask-phrase recall~\citep{rasheed2024glamm}, which is local: it scores only the annotated phrase and mask pairs.
VL-Assoc instead uses a VLM judge to score the association between every predicted object and its description, needs no annotation, and is therefore global (\cref{sec:vlassoc}).\looseness=-1

\paragraph{Concept Bottleneck Models} route their predictions through human-interpretable concepts that a reader can inspect and edit: to classify a bird, the model first predicts concepts such as \textit{a long beak} or \textit{striped wings}, and the label follows from those activations alone.
The framework has evolved from requiring dense concept annotations~\citep{koh2020concept} to post-hoc conversion of pretrained models via CLIP-derived concept vectors~\citep{yuksekgonul2023pcbm}, to fully label-free pipelines that automate both concept generation and scoring~\citep{oikarinen2023labelfree, yang2023labo}, all for image classification.
Later work grounds concept annotations through detection~\citep{srivastava2024vlgcbm}, produces spatial heatmaps instead of scalar activations~\citep{benou2025show}, opens the vocabulary after training~\citep{tan2024opencbm}, or models several objects at once~\citep{steinmann2025object}.
Beyond classification, CB-LLM~\citep{sun2024concept} inserts concept bottlenecks into text-only LLMs, and CB-AE~\citep{kulkarni2025interpretable} applies them to generative models.\looseness=-1

Most of these draw concepts from a vocabulary closed at training time, usually over images curated around a single object, and none performs free-form generation in a multimodal setting.
Vision and language change what a concept has to be: in a free-form caption, the thing a reader wants explained is an object in the scene, and which objects are present is not known before the image is seen.
Our concepts are therefore defined per input and come from the image, not from a label set fixed in advance.\looseness=-1

\paragraph{Object-centric representations and post-hoc interpretability.}
Object-centric learning represents a scene as a set of objects rather than one global vector; recent work brings this to real images by reconstructing self-supervised features~\citep{seitzer2023dinosaur}, conditions the objects on language so a user can choose which to extract~\citep{didolkar2025ctrlo}, and uses them as an MLLM's visual tokens~\citep{chi2025slotmllm}.
Sparse autoencoders (SAEs) decompose activations into monosemantic features~\citep{bricken2023monosemanticity, gao2024scaling} and now extend to multimodal models: SAE-V~\citep{lou2025saev} discovers cross-modal features in MLLMs, and CB-SAE~\citep{kulkarni2025cbsae} adds concept bottleneck structure to SAEs for better interpretability and steerability.
M-CBM~\citep{de2026learning} and PCBM-ReD~\citep{gong2026concepts} use SAE-extracted or sparse-decomposed concepts to build post-hoc CBMs.
Concept-based MLLM analysis methods~\citep{parekh2024coxlmm, zhang2024lmms} extract interpretable directions from internal representations, and L2S~\citep{parekh2025l2s} uses them for input-dependent steering.\looseness=-1 

Object-centric methods supply objects as input tokens, but no word written about them is tied to a particular object, while SAE and concept analyses study a trained model and keep their concepts in representation space, where an activation pattern can be inspected but not traced back to the pixels behind it.
Our bottleneck is part of the model, not a study of it, and each concept comes with a mask alongside its words, so it can be checked against the image.\looseness=-1

\vspace{-2mm}
\section{Method}
\label{sec:method}

\begin{figure*}[t]
    \centering
    \includegraphics[width=0.8\textwidth]{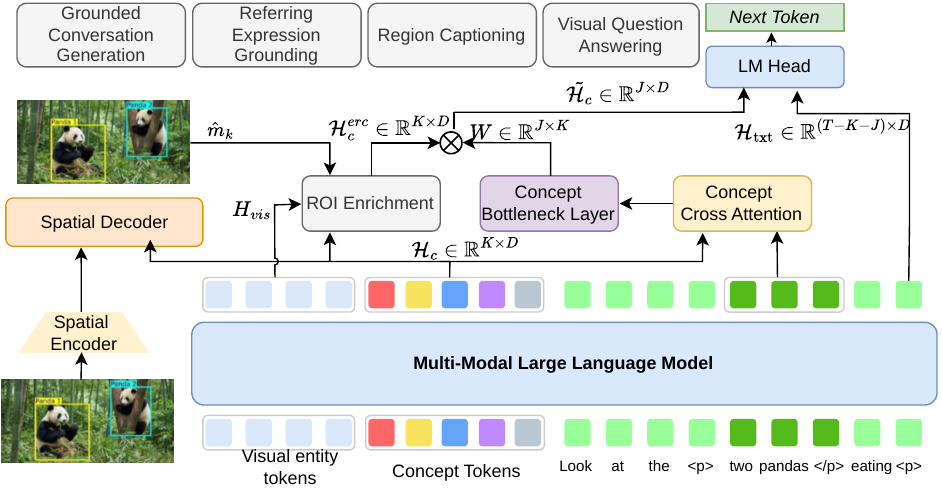}
    
    \caption{\textbf{Architecture overview.}
    An image $I$ and a text prompt are processed by an LLM augmented with $K$ learnable concept tokens.
    The resulting concept hidden states $\mcH_c$ feed two streams:
    a \emph{spatial grounding} stream that predicts per-concept bounding boxes and segmentation masks via a DETR-style decoder, and
    a \emph{language generation} stream that routes object-caption tokens through a concept bottleneck layer.
    Predicted masks are pooled back into concept representations via ROI enrichment, creating a feedback loop between the two streams.
    Object mentions in the caption are delimited by \texttt{<p>}\ldots\texttt{</p>}, as in \emph{``Look at the \texttt{<p>}two pandas\texttt{</p>} eating\ldots''}, and each mention is written from the concept token $c_k$ whose box $\hat{\bb}_k$ and mask $\hat{m}_k$ ground it.
    The same architecture supports grounded conversation generation, multi-referring expression segmentation, region captioning, and visual question answering.
}
    \label{fig:architecture}
\end{figure*}
We present \taskshortname, a framework that gives a multimodal large language model an explicit concept bottleneck for interpretable, grounded text generation (\cref{fig:architecture}).
The difficulty is to place object-centric intermediate representations inside an autoregressive language model without giving up its generative fluency.
We do this with three components.
First, a set of learnable concept tokens acts as an information bottleneck inside the LLM, each token carrying image-conditioned information about a single object (\cref{subsec:method:cbmllm}).
Second, we ground these concepts spatially, using the concept tokens as queries in a DETR-style decoder that predicts boxes and masks, and feeding the resulting region features back into the concept representations (\cref{subsec:method:spatial}).
Third, we route the concept representations into caption generation at object-mention positions, so that every described object is written through the bottleneck while the surrounding text is not (\cref{subsec:method:language}).
Training objectives and inference follow in \cref{subsec:method:training}.\looseness=-1

\paragraph{Preliminaries.}
Given an image $I \in \mathbb{R}^{3 \times H \times W}$ and a text prompt, the model predicts a caption $\hat{\bx} = (\hat{x}_1, \ldots, \hat{x}_{T'})$ in which object mentions are delimited by the special tokens \texttt{<p>}\ldots\texttt{</p>}.
For each delimited mention it also predicts a bounding box $\hat{\bb}_k \in [0,1]^4$ and a segmentation mask $\hat{m}_k \in \{0,1\}^{H \times W}$ that localise the object in~$I$.
Two visual encoders take part.
The MLLM's own vision encoder converts $I$ into the visual tokens that the language model reads.
Beside it we use a separate spatial encoder $\mathrm{SpatialEnc}$, the image encoder of SAM~3~\citep{carion2026sam}, which supplies the multi-scale feature maps that the spatial decoder attends over.
The first encoder serves language, the second serves localisation, and the concept tokens are what hold the two together.

\vspace{-1.5mm}
\subsection{Concept tokens as a learnable bottleneck}
\label{subsec:method:cbmllm}

A vision encoder turns the image into visual tokens, and the MLLM processes them together with the text prompt in a single forward pass, so every hidden state it produces mixes everything read up to that point.
No position in the sequence stands for one object in the image.
Classical Concept Bottleneck Models~\citep{koh2020concept, oikarinen2023labelfree} avoid this for classification by routing the prediction through named concepts, so that the activations say what the label was predicted from.\looseness=-1

Placing such a bottleneck in a generative MLLM is not a matter of attaching a concept layer to the output.
Generation reads the language model's hidden states at every step, so a bottleneck kept outside the model would need a further step to align its concepts back into that space, and what the concepts explain would no longer be what the words are written from.
We therefore place it inside the sequence.\looseness=-1

As in the introduction, a \emph{concept} is an object: it is grounded in the image and can be referred to in the caption.
To realise this, we introduce $K$ learnable \emph{concept tokens} $c_1, \ldots, c_K$ as special entries in the vocabulary.
$K$ is fixed for all images and is set as an upper bound on the number of objects a single image is expected to contain, so that tokens beyond the objects actually present are left unassigned.
The input is laid out in three parts, the task prompt, then the visual tokens, then the concept tokens, and the full sequence is processed jointly by the MLLM.
Causal self-attention lets each concept token attend to the prompt and to every visual token, so each one becomes a representation of the image conditioned on the task, which matters when the prompt names a particular object or region, as in referring segmentation and region captioning.
We extract the hidden states at concept-token positions as the object-centric representations $\mcH_c \in \mathbb{R}^{K \times D}$ (labelled $\mcH_c$ in \cref{fig:architecture}), taken from the full hidden-state matrix $\mcH \in \mathbb{R}^{T \times D}$.\looseness=-1

This borrows the setup of DETR's object queries~\citep{carion2020detr}: a fixed-size set of learned vectors, matched one to one with the objects present, each specialising to a different object over training.
Unlike DETR queries, ours specialise through causal self-attention inside the language model rather than cross-attention onto a feature map, and they do not end at a box: they go on to write the words for the object they ground.
In how they are formed, the tokens resemble object slots~\citep{locatello2020slot}, with no fixed identity across images; what makes them concepts in the CBM sense is that object mentions are generated only through them, each with a mask that shows what it stands for. A token therefore carries no fixed name: its meaning in an image is read from the mask it predicts and the words written from it, making the tokens object slots used as a bottleneck rather than a fixed concept vocabulary.\looseness=-1

$\mcH_c$ feeds two complementary pathways, both depicted in \cref{fig:architecture}: a \emph{spatial grounding} stream (left, \cref{subsec:method:spatial}) that localises each concept in the image, and a \emph{language generation} stream (right, \cref{subsec:method:language}) that routes concept representations into caption generation.\looseness=-1

\vspace{-1.5mm}
\subsection{From concepts to spatial grounding}
\label{subsec:method:spatial}

A concept vocabulary fixed before training cannot serve a scene whose objects change from image to image and whose concepts must each be tied to a region~\citep{koh2020concept}.
We therefore let concepts be defined \emph{dynamically}.
Rather than scoring a predetermined vocabulary, the model uses one concept token for each object it finds in the image, and the spatial decoder ties each of them to a region, so both the number of concepts and their meanings follow from the scene in front of the model.\looseness=-1

\paragraph{Concept queries and spatial decoding.}
In the left stream of \cref{fig:architecture}, the concept states $\mcH_c$ are projected into queries
\begin{equation}
    Q = s \cdot \frac{W_q \mcH_c}{\lVert W_q \mcH_c \rVert_2} \;\in\; \mathbb{R}^{K \times d},
    \label{eq:concept_query}
\end{equation}
where $W_q$ is a learned linear map, the $\ell_2$ normalisation is applied to each query after the projection, and $s$ is a scale factor that restores the magnitude the decoder expects.
The queries are passed to a DETR-style decoder that attends to the multi-scale features of $\mathrm{SpatialEnc}(I)$ and returns per concept a box $\hat{\bb}_k$, an objectness logit $\hat{l}_k$ and a mask $\hat{m}_k$:
\begin{equation}
    \{\hat{\bb}_k, \hat{l}_k, \hat{m}_k\}_{k=1}^{K} = \mathrm{DETRDec}(Q,\; \mathrm{SpatialEnc}(I)).
    \label{eq:detr_dec}
\end{equation}
Grounding each query in a region is what keeps a concept token attached to one object rather than to the scene as a whole.\looseness=-1

We supervise these predictions with Hungarian matching between the $K$ predictions and the ground-truth objects, following DETR.
The matching cost combines the objectness term with the same $\ell_1$ and GIoU~\citep{rezatofighi2019giou} box terms that appear in the loss, and matched pairs are then supervised by $\mcL_{\mathrm{box}}$ ($\ell_1$ and GIoU) and $\mcL_{\mathrm{mask}}$ (focal~\citep{lin2017focal} and dice~\citep{milletari2016v}).
Because the assignment is one to one, no two concept tokens can claim the same object, and this is the pressure that separates the $K$ tokens instead of letting them collapse onto a common representation.
Tokens left unmatched are assigned the no-object class $\varnothing$ and are supervised only through $\hat{l}_k$, with their boxes and masks discarded.
The objectness logits are used again at inference, where they decide which of the $K$ concept tokens hold real objects (\cref{subsec:method:training}).\looseness=-1

\paragraph{ROI enrichment.}
The predicted masks feed back into the concept representations through the ROI Enrichment module of \cref{fig:architecture}.
For each concept we mask-pool $H_{vis}$, the LLM hidden states at visual-token positions, using $\hat{m}_k$ as soft weights, which gives a region feature $r_k$.
Adding these region features back to the concept states, scaled by a fixed $\lambda$ (see supplement), gives the enriched representations $\mcH_c^{erc}$.
This closes a feedback loop between the two streams: a sharper mask hands the concept more precise region-level evidence, and a more region-specific concept hands the decoder a better query.\looseness=-1

\vspace{-1.5mm}
\subsection{From concepts to language generation}
\label{subsec:method:language}

Grounded concept representations are of little use unless the caption is written from them.
We therefore route them into generation.
Of the $T$ positions in the sequence, $K$ hold concept tokens and $J$ fall inside object mentions, that is, inside a \texttt{<p>}\ldots\texttt{</p>} span; we write $\mcH_{\mathrm{ent}} \in \mathbb{R}^{J \times D}$ for the hidden states at those $J$ positions.
These are the only positions that go through the bottleneck: each of them is made aware of the concepts, then made to choose among them, and is finally generated from the concepts it chose.\looseness=-1

\paragraph{Concept cross attention.}
A token inside an object mention has attended to the image and to the words before it, but the concept tokens sit in their own block of the sequence, and nothing so far tells this token what any of them has come to stand for.
We therefore let the mention states cross-attend to the concept states first, with $\mcH_{\mathrm{ent}}$ as queries and $\mcH_c$ as keys and values (the Concept Cross Attention block in \cref{fig:architecture}):
\begin{equation}
    \hat{\mcH}_{\mathrm{ent}} = \mathrm{CCA}(\mcH_{\mathrm{ent}},\, \mcH_c) \in \mathbb{R}^{J \times D}.
    \label{eq:cca}
\end{equation}
The shape does not change and nothing is mixed or reduced: this step only makes each mention token aware of which concepts are available and what each one represents, so that the choice it makes next is informed rather than blind.\looseness=-1

\paragraph{Concept bottleneck layer.}
The concept bottleneck layer $f_{\mathrm{CBL}}$ in \cref{fig:architecture} is a single linear map that turns each of those $J$ states into a $K$-dimensional activation over the concepts:
\begin{equation}
    W = f_{\mathrm{CBL}}(\hat{\mcH}_{\mathrm{ent}}) \in \mathbb{R}^{J \times K},
    \label{eq:cbl_weights}
\end{equation}
where $W_{j,k}$ says how strongly the $j$-th object-mention token activates concept $k$. We use these scores directly as mixing weights, so the entries of $W$ are unconstrained real numbers.
Having just attended to the concepts, a mention token is trained to give the largest score to the concept it is describing, so each row of $W$ acts as a soft selection among the $K$ concepts.
At inference the map is applied one position at a time, giving a single row $w_t \in \mathbb{R}^{1 \times K}$ per decoding step.
Using these rows to mix the enriched concept representations gives the bottlenecked hidden states
\begin{equation}
    \tilde{\mcH}_c = \mathrm{LN}\!\bigl(W \cdot \mcH_c^{erc}\bigr) \in \mathbb{R}^{J \times D},
    \label{eq:cbl_hidden}
\end{equation}
where $\mathrm{LN}$ is a layer normalisation we add on top of the mixture, so that $\tilde{\mcH}_c$ and $\mcH_{\mathrm{txt}}$ reach the shared language modelling head on the same scale.
Every object mention is therefore written from a weighted combination of the $K$ concept embeddings, and those weights record which concepts it was written from.
The constraint is deliberately scoped.
It applies to the object mentions, which are the spans that carry a mask and the spans a reader can check against the image, while articles, verbs and relations outside the mentions are generated from $\mcH_{\mathrm{txt}}$ as before, which is what keeps the surrounding text fluent.\looseness=-1

\paragraph{Concept activation routing.}
As depicted by the dual paths into the LM head in \cref{fig:architecture}, the $J$ object-mention tokens are generated from the bottlenecked representations $\tilde{\mcH}_c \in \mathbb{R}^{J \times D}$, while the remaining $T-K-J$ text tokens are generated from their own hidden states $\mcH_{\mathrm{txt}} \in \mathbb{R}^{(T-K-J) \times D}$.
A span mask selects between the two paths.
The delimiters \texttt{<p>} and \texttt{</p>} are ordinary vocabulary entries that the model emits autoregressively, and a span opens once \texttt{<p>} has been emitted and closes at \texttt{</p>}, so at every step the path is decided by tokens the model has already produced.
We train with next-token cross-entropy $\mcL_{\mathrm{CE}}$ over the full caption, computed on bottlenecked logits inside the spans and on the original logits outside them.\looseness=-1

Every token of the caption therefore comes from one of these two paths.
Object mentions are written from the concepts, and their activation rows record which concepts were used.
All other words, such as articles, verbs and relations outside the mentions, are written from $\mcH_{\mathrm{txt}}$ as in the base MLLM.
These words are not cut off from the concepts: the concept tokens come before the generated caption in the sequence, so causal attention lets every caption token read them. Tokens inside a mention, including any attributes written within it, all go through the bottleneck. Two decisions stay on the standard path, however: the \texttt{<p>} that opens a mention is emitted from $\mathcal{H}_{\text{txt}}$, so whether an object is mentioned is decided outside the bottleneck, and the activation row $w_t$ is computed from a hidden state that has read the image, the prompt and the preceding text.
What they lack is an explicit record of the concept they used, so our interpretability claims cover object mentions only (see supplement).\looseness=-1

An object span should be written from one grounded concept, so its activations should concentrate on the concept token that the spatial decoder matched to the same object.
We supervise this with a grounding alignment loss.
A mention usually spans several of the $J$ tokens, so let $s$ index the object mentions, $\mathrm{span}(s) \subseteq \{1, \ldots, J\}$ be the token positions of the $s$-th mention, and $W_{\mathrm{span}(s)}$ the corresponding rows of $W$.
Reusing the Hungarian assignment $\pi^*$ of \cref{subsec:method:spatial}, which pairs mention $s$ with concept $k$ through the ground-truth boxes, we ask activations to peak at the assigned concept:
\begin{equation}
    \mcL_{\mathrm{gnd}} = \frac{1}{|\pi^*|} \sum_{(k,s) \in \pi^*} \mathrm{CE}\!\bigl(W_{\mathrm{span}(s)},\; k\bigr),
    \label{eq:gnd_loss}
\end{equation}
where $\mathrm{CE}(\cdot, k)$ is the per-position cross-entropy towards $k$.\looseness=-1

\vspace{-1.5mm}
\subsection{Training and inference}
\label{subsec:method:training}

\paragraph{Joint training.}
The total training loss is a weighted combination of the four objectives introduced above:
\begin{equation}
    \mcL = \lambda_{\mathrm{CE}}\,\mcL_{\mathrm{CE}} + \lambda_{\mathrm{box}}\,\mcL_{\mathrm{box}} + \lambda_{\mathrm{mask}}\,\mcL_{\mathrm{mask}} + \lambda_{\mathrm{gnd}}\,\mcL_{\mathrm{gnd}}.
    \label{eq:total_loss}
\end{equation}
The loss weights are set once and held fixed across every experiment; their values are in the supplement.
The LLM itself is adapted with LoRA~\citep{hu2022lora} on its attention and feed-forward projections.
LoRA does not apply to the modules we add: the concept-to-query projection of \cref{eq:concept_query}, the concept bottleneck layer $f_{\mathrm{CBL}}$, the spatial decoder and $\mathrm{SpatialEnc}$ are trained separately, and the supplement lists them.
We use a cosine learning-rate schedule with warmup (see supplement).\looseness=-1

\paragraph{Inference.}
During the prefill pass the MLLM processes the full input sequence of task prompt, visual tokens and concept tokens, and the concept hidden states $\mcH_c$ are extracted.
The spatial decoder then produces boxes and masks for all $K$ concepts and ROI enrichment is applied.
This happens once, in a single decoder pass whose cost is the same whether the image holds two objects or twenty, and $\mcH_c^{erc}$ is cached for the duration of decoding.
Each new token's activation row is then computed from its own hidden state and mixed with the cached $\mcH_c^{erc}$; tokens inside an object span take the bottlenecked path and all others the standard path.\looseness=-1

After generation we parse the object spans and assign a concept token to each.
A per-token argmax over $W$ would let two spans claim the same concept, which is inconsistent with the one-to-one structure the model was trained under, so we resolve all spans together instead.
We average the activations over each span, normalise them, and solve
\begin{equation}
    \pi^*_{\mathrm{inf}} = \arg\min_{\pi} \sum_{(s, k) \in \pi} -\bar{W}_{\mathrm{span}(s), k},
    \label{eq:inf_matching}
\end{equation}
where $\bar{W}_{\mathrm{span}(s)}$ is the normalised mean activation vector for mention $s$.
Negating the activations turns a maximum-weight assignment into the minimisation that the Hungarian algorithm solves, so the chosen span-concept pairs carry as much total activation as possible while no concept is used twice.
Concept tokens whose objectness $\hat{l}_k$ marks them $\varnothing$ are excluded from the assignment.
If a caption held more mentions than available concepts, the extra ones would be left without a concept; with $K{=}200$ this rarely arises, as fewer than 0.5\% of GCG images hold more than 200 objects.
This reads the activations the model produced rather than overriding them, and only settles them jointly.
Each span then inherits the box $\hat{\bb}_k$ and mask $\hat{m}_k$ of its concept, so every object mention arrives with a grounded region and the concept activations behind it. 
Because the spatial decoder runs once during prefill, the cost of grounding is fixed per input and does not grow with the length of the caption.
Decoding itself adds only the per-position projection $f_{\mathrm{CBL}}$ and the mixture of \cref{eq:cbl_hidden} on top of ordinary autoregressive generation.\looseness=-1

\begin{table*}[t]
\centering
\renewcommand{\arraystretch}{0.9}
\small
\tabcolsep=0.14cm
\caption{Comparing \taskshortname{} against grounded MLLMs on the GCG task.
Metrics are METEOR (M), CIDEr (C), AP50, mIoU, and mask recall.
Baseline numbers are those published by each method, and a dash marks a metric the original paper does not report; LISA* is adapted for GCG. Qwen2.5-VL-3B + SAM3 is our own baseline; its predicted boxes prompt SAM 3 for masks.}
\vspace{-3mm}
\begin{tabular}{l ccccc ccccc}
\toprule
& \multicolumn{5}{c}{Validation Set} & \multicolumn{5}{c}{Test Set} \\
\cmidrule(r){2-6} \cmidrule(r){7-11}
Model & M & C & AP50 & mIoU & Recall & M & C & AP50 & mIoU & Recall \\
\midrule
BuboGPT~\cite{zhao2023bubogpt}          & \textbf{17.2} & 3.6  & 19.1 & 54.0 & 29.4 & \textbf{17.1} & 3.5  & 17.3 & 54.1 & 27.0 \\
Kosmos-2~\cite{peng2023kosmos}          & 16.1 & 27.6 & 17.1 & 55.6 & 28.3 & 15.8 & 27.2 & 17.2 & 56.8 & 29.0 \\
LISA*~\cite{lai2024lisa}                & 13.0 & 33.9 & 25.2 & 62.0 & 36.3 & 12.9 & 32.2 & 24.8 & 61.7 & 35.5 \\
GLaMM~\cite{rasheed2024glamm}          & 16.2 & 47.2 & 30.8 & 66.3 & 41.8 & 15.8 & 43.5 & 29.2 & 65.6 & 40.8 \\
OMG-LLaVA~\cite{zhang2024omgllava}       & 14.9 & 41.2 & 29.9 & 65.5 & --   & 14.5 & 38.5 & 28.6 & 64.7 & --   \\
Sa2VA-8B~\cite{yuan2025sa2va}           & 16.0 & 45.8 & 31.0 & 66.8 & 49.6 & 15.7 & 42.6 & 30.1 & 66.3 & 47.9 \\
Qwen2.5-VL-3B~\cite{Qwen2.5-VL} + SAM~3~\cite{carion2026sam} & 14.6 & 22.4 & 12.3 & 48.7 & 21.5 & 14.3 & 20.9 & 11.8 & 47.9 & 20.6 \\
\rowcolor{SkyBlue!20}
\taskshortname{} (Ours) & 17.1 & \textbf{47.5} & \textbf{32.1} & \textbf{67.9} & \textbf{58.4} & 16.5 & \textbf{43.9} & \textbf{31.4} & \textbf{68.2} & \textbf{55.4} \\
\bottomrule
\end{tabular}
\vspace{-3mm}
\label{tab:gcg_comparison}
\end{table*}

\begin{table*}[t]
\centering
\renewcommand{\arraystretch}{0.9}
\small
\tabcolsep=0.14cm
\caption{Multi-referring expression segmentation on Multi-RefCOCO/+/g, the multi-referring setting adopted from MMR~\cite{jang2025mmr}.
We report cIoU on the three dataset groups.
For Qwen2.5-VL, its predicted boxes prompt SAM~3 for masks (prompts in supplement).}
\vspace{-3mm}
\begin{tabular}{l ccc ccc cc}
\toprule
& \multicolumn{3}{c}{Multi-RefCOCO} & \multicolumn{3}{c}{Multi-RefCOCO+} & \multicolumn{2}{c}{Multi-RefCOCOg} \\
\cmidrule(r){2-4} \cmidrule(r){5-7} \cmidrule(r){8-9}
Method & val & testA & testB & val & testA & testB & val(U) & test(U) \\
\midrule
LISA-7B~\cite{lai2024lisa}                   & 34.0 & 32.7 & 36.4 & 28.2 & 28.6 & 28.5 & 45.2 & 48.7 \\
LISA-Llama2-13B~\cite{lai2024lisa}            & 33.2 & 32.6 & 32.4 & 27.7 & 29.9 & 26.7 & 44.0 & 47.1 \\
GSVA-7B~\cite{xia2024gsva}                  & 50.7 & 53.3 & 47.8 & 44.8 & 47.4 & 40.6 & 47.7 & 48.6 \\
GLaMM~\cite{rasheed2024glamm}                & 30.8 & 32.0 & 30.0 & 28.8 & 29.6 & 27.2 & 32.5 & 35.0 \\
M\textsuperscript{2}SA-7B~\cite{jang2025mmr}  & 71.3 & 73.3 & 67.2 & 61.8 & 65.3 & 55.8 & 62.0 & 63.6 \\
Qwen2.5-VL-3B~\cite{Qwen2.5-VL} + SAM~3~\cite{carion2026sam} & 52.4 & 54.0 & 49.6 & 45.1 & 48.5 & 40.3 & 47.8 & 49.2 \\
\rowcolor{SkyBlue!20}
\taskshortname{} (Ours) & \textbf{73.9} & \textbf{75.1} & \textbf{68.9} & \textbf{63.4} & \textbf{70.2} & \textbf{58.2} & \textbf{63.8} & \textbf{65.0} \\
\bottomrule
\end{tabular}
\vspace{-3mm}
\label{tab:multiref_table}
\end{table*}

\vspace{-2mm}
\section{Experiments}
\label{sec:experiments}

We evaluate \taskshortname on four tasks: grounded conversation generation, multi-referring expression segmentation, region captioning, and visual question answering. We then ablate the pre-training curriculum and the method components.\looseness=-1

\paragraph{Datasets and metrics.}
For grounded conversation generation (GCG) we follow the GLaMM protocol~\citep{rasheed2024glamm}: the model produces a caption in which every mentioned object is grounded with a segmentation mask. Caption quality is measured with METEOR~\citep{banerjee2005meteor} (M) and CIDEr~\citep{vedantam2015cider} (C), grounding quality with AP50 and mIoU, and coverage of the annotated objects with mask recall. Multi-referring expression segmentation is evaluated on RefCOCO/+/g~\citep{kazemzadeh2014referitgame,yu2016modeling,mao2016generation}, following a multi-referring protocol inspired by MMR~\citep{jang2025mmr}: we ground all referring expressions for an image jointly rather than one at a time. We report cIoU. Region captioning is evaluated on RefCOCOg with METEOR and CIDEr, and visual question answering on the GQA~\citep{hudson2019gqa} test-dev balanced split with accuracy.\looseness=-1

\paragraph{VL-Assoc.}
\label{sec:vlassoc}
Mask recall only scores an object when a human annotator wrote it down, and compares the text through a similarity model~\citep{zhang2020bertscore}.
We therefore introduce \textbf{VL-Assoc}, which asks a different question without needing annotations: for every object a model segmented, is the description it attached to that object the right one?
Each model supplies its own masks, its own object descriptions, and its own claimed linkage between them.
An independent MLLM judge then sees the image, the image with one mask highlighted, and the full list of descriptions, and re-derives which descriptions belong to that region.
Agreement between the model's linkage and the judge's gives a per-mask precision and recall.
We chance-correct both, since the candidate pool size $N$ is set by the model under evaluation and a model that emits fewer descriptions faces an easier selection problem; the corrected scores P\textsuperscript{adj} and R\textsuperscript{adj} are the ones that compare across models.
We validate the metric in the supplement, where we report its agreement with human judgements and repeat the evaluation with two further open-weight judges, alongside the full formulation.\looseness=-1 

\paragraph{Pre-training.}
The concept tokens are new vocabulary entries and carry no meaning on their own, so we pre-train them on COCONut-PanCap~\citep{deng2025coconutpancap} in two stages before the main multi-task stage. The first trains mask prediction alone: with no caption supervision, the $K$ concept tokens learn to bind panoptic categories to image regions through the spatial decoder. The second trains panoptic captioning jointly with mask prediction on the same data, so each concept must now describe the category it localises and not only segment it. The supplement quantifies the contribution of each stage.\looseness=-1

\paragraph{Implementation details.}
\label{sec:impl_details}
We build \taskshortname on Qwen2.5-VL~\citep{Qwen2.5-VL} and use $K{=}200$ concept tokens, matching the number of object queries in the SAM~3 decoder; fewer than 0.5\% of GCG images hold more than 200 objects, so $K$ rarely limits how many objects a caption can ground (see supplement). The LLM is adapted with LoRA (rank 64) on the attention and feed-forward projections, while the concept bottleneck layer and the concept-to-query projection are trained from scratch and the SAM~3 spatial encoder and decoder are fine-tuned alongside them. We use a cosine learning-rate schedule with warmup and train on 4 L40S GPUs. Further details are in the supplement. At inference \taskshortname{} takes 2.4\,s and 11.6\,GB per image, against 2.3\,s and 10.9\,GB for Qwen2.5-VL-3B with SAM~3. The supplement also gives qualitative results, including scenes with repeated categories, steering, removing and replacing concepts, the prompts of the Qwen2.5-VL baseline, limitations and failure cases.\looseness=-1

\begin{table}[tb]
\centering
\renewcommand{\arraystretch}{0.9}
\small
\tabcolsep=0.14cm
\caption{\textbf{VL-Assoc on 100 GranDf test images} evaluated with Gemini 3.6 Flash as the judge. Baseline predictions come from our own runs of the released checkpoints. $\bar{N}$ is the average number of object descriptions per image, that is, the candidate-pool size.
P and R are raw precision and recall; P\textsuperscript{adj} and R\textsuperscript{adj} are chance-corrected and comparable, since raw scores reward a small candidate pool.\looseness=-1}
\vspace{-3mm}
\begin{tabular}{l c cc cc}
\toprule
Model & $\bar{N}$ & P & R & P\textsuperscript{adj} & R\textsuperscript{adj} \\
\midrule
Kosmos-2~\cite{peng2023kosmos}   & 3.58 & 88.1 & 89.7 & 83.6 & 85.7 \\
GLaMM~\cite{rasheed2024glamm}    & 3.04 & 91.0 & 92.0 & 86.7 & 88.1 \\
Sa2VA~\cite{yuan2025sa2va}     & 4.54 & 92.2 & 91.6 & 90.0 & 89.2 \\
\midrule
\rowcolor{SkyBlue!20}
\taskshortname{} (Ours) & 5.23 & \textbf{95.8} & \textbf{97.2} & \textbf{94.8} & \textbf{96.5} \\
\bottomrule
\end{tabular}
\vspace{-3mm}
\label{tab:vlassoc}
\end{table}

\vspace{-1.5mm}
\subsection{Main results}
\label{sec:main_results}

\paragraph{Grounded conversation generation.}
\Cref{tab:gcg_comparison} compares \taskshortname with grounded MLLMs on GCG. \taskshortname improves over GLaMM~\citep{rasheed2024glamm} on every metric, by 0.9 METEOR, 0.3 CIDEr, 1.3 AP50 and 1.6 mIoU on validation. The gain is concentrated almost entirely in mask recall, which improves by 16.6 points on validation (58.4 vs.\ 41.8) and by 14.6 points on test (55.4 vs.\ 40.8), while caption quality is on par with GLaMM. The gains in METEOR, recall, AP50 and mIoU are significant ($p<0.05$, paired randomisation test), while the CIDEr difference is not (see supplement). Describing each object from the concept that localises it, with region features fed back through ROI enrichment, keeps every mention tied to a localised region rather than to a language prior, which is what raises recall. \taskshortname{} also exceeds the more recent OMG-LLaVA~\citep{zhang2024omgllava} and Sa2VA-8B~\citep{yuan2025sa2va} on every metric (recall 58.4 vs.\ 49.6 for Sa2VA). The Qwen2.5-VL-3B + SAM~3 baseline shares our backbone and segmenter but has no concept tokens, and it trails on every metric.
On \textbf{VL-Assoc} (\cref{tab:vlassoc}; baselines run from their released checkpoints), \taskshortname{} scores 94.8 P\textsuperscript{adj} and 96.5 R\textsuperscript{adj} against 90.0 and 89.2 for Sa2VA, despite the largest candidate pool ($\bar{N}=5.23$). The gap over GLaMM holds even on images where GLaMM names at least as many objects as \taskshortname{} (see supplement).\looseness=-1

\paragraph{Multi-referring expression segmentation.}
We evaluate on the multi-referring versions of the RefCOCO benchmarks: Multi-RefCOCO, Multi-RefCOCO+, and Multi-RefCOCOg. Here every referring expression of an image is grounded jointly, a harder setting adopted from MMR~\citep{jang2025mmr} that suits our design, since each concept token holds its own referent. \taskshortname{} outperforms the best prior model, M\textsuperscript{2}SA-7B, on all eight splits (\cref{tab:multiref_table}), by 2.6 cIoU on Multi-RefCOCO val (73.9) and by up to 4.9 cIoU on Multi-RefCOCO+ testA (70.2), significant on seven of eight splits (see supplement).\looseness=-1

\begin{table}[tb]
\centering
\renewcommand{\arraystretch}{0.9}
\small
\caption{RefCOCOg region captioning.
We report METEOR and CIDEr.}
\vspace{-3mm}
\begin{tabular}{l cc}
\toprule
\multirow{2}{*}{Method} & \multicolumn{2}{c}{RefCOCOg} \\
\cmidrule(lr){2-3}
 & METEOR & CIDEr \\
\midrule
GRiT~\cite{wu2024grit}      & 15.2 & 71.6 \\
Kosmos-2~\cite{peng2023kosmos}   & 14.1 & 62.3 \\
GLaMM~\cite{rasheed2024glamm}    & 16.1 & 101.9 \\
Groma~\cite{ma2024groma}        & 16.8 & 107.3 \\
Qwen2.5-VL-3B~\cite{Qwen2.5-VL} & 13.9 & 58.2 \\
\rowcolor{SkyBlue!20}
\taskshortname{} (Ours) & \textbf{17.3} & \textbf{109.7} \\
\bottomrule
\end{tabular}
\vspace{-3mm}
\label{tab:regioncap}
\end{table}

\paragraph{Region captioning.}
On RefCOCOg the model must describe a specific region of the image, given as an input box. The concept tokens are already object-centric, and here the bottleneck is intervened on rather than only read (more steering in the supplement): the region is supplied instead of predicted, so we up-weight the concept whose predicted box best overlaps it and let that concept write the caption. \taskshortname{} therefore achieves SoTA results on the benchmark (\cref{tab:regioncap}), improving over the prior best model, Groma, by 0.5 METEOR (17.3 vs.\ 16.8) and 2.4 CIDEr (109.7 vs.\ 107.3); only the CIDEr gain is significant ($p{=}0.01$; see supplement).
\begin{table}[tb]
\centering
\renewcommand{\arraystretch}{0.9}
\small
\caption{Performance on the GQA test-dev balanced split.
Grey rows are specialist VQA models; the rest are generalist MLLMs.\looseness=-1}
\vspace{-3mm}
\begin{tabular}{l c}
\toprule
Method & Acc.\ (\%) \\
\midrule
\rowcolor{gray!20}
LCGN~\cite{hu2019language}           & 55.8 \\
\rowcolor{gray!20}
LXMERT~\cite{tan2019lxmert}         & 60.0 \\
\rowcolor{gray!20}
NSM~\cite{hudson2019learning}       & 63.0 \\
\rowcolor{gray!20}
CFR~\cite{nguyen2022coarse}         & 72.1 \\
\midrule
BLIP-2~\cite{li2023blip}           & 44.7 \\
ViperGPT~\cite{suris2023vipergpt}    & 48.1 \\
FlexCap-LLM~\cite{dwibedi2024flexcap}  & 48.8 \\
InstructBLIP~\cite{dai2023instructblip}  & 49.5 \\
\rowcolor{SkyBlue!20}
\taskshortname{} (Ours) & \textbf{51.7} \\
\bottomrule
\end{tabular}
\vspace{-3mm}
\label{tab:gqa}
\end{table}

\paragraph{Visual question answering.}
We evaluate visual question answering on the GQA test-dev balanced split, and test \taskshortname{} directly, without any task-specific fine-tuning. Since the model is trained for fine-grained captioning and for grounding object categories, it develops a more detailed understanding of the scene, which carries over to the fine-grained reasoning GQA requires. \taskshortname{} therefore improves over the best comparable model, InstructBLIP (\cref{tab:gqa}), by 2.2 points ($p<0.001$; see supplement).

\vspace{-1mm}
\vspace{-1.5mm}
\subsection{Ablations}
\label{sec:ablations}

We ablate on GCG validation, which exercises captioning and grounding at once. \Cref{tab:abl_components} adds the components one at a time. The supplement ablates the pre-training curriculum: each stage helps, and the full one is best on every metric.\looseness=-1

\begin{table}[tb]
\centering
\renewcommand{\arraystretch}{0.9}
\small
\tabcolsep=0.12cm
\caption{Effect of method components on GCG validation.
Rows cumulatively add the grounding alignment loss (GND), ROI enrichment (ROI) and concept cross attention (CCA) to the base model; the last row is our full model.
\emph{Ours w/o CBL} keeps every component but writes mentions from the cross-attention output.}
\vspace{-3mm}
\begin{tabular}{l ccccc}
\toprule
& M & C & AP50 & mIoU & Recall \\
\midrule
Base    & 16.0 & 42.9 & 26.3 & 62.8 & 47.6 \\
$+$ GND & 16.4 & 44.7 & 28.9 & 65.0 & 53.2 \\
$+$ ROI & 16.8 & 46.3 & 30.2 & 66.4 & 56.1 \\
\midrule
Ours w/o CBL & 16.7 & 45.6 & 29.0 & 66.1 & 52.4 \\
\rowcolor{SkyBlue!20}
$+$ CCA (Ours) & \textbf{17.1} & \textbf{47.5} & \textbf{32.1} & \textbf{67.9} & \textbf{58.4} \\
\bottomrule
\end{tabular}
\vspace{-3mm}
\label{tab:abl_components}
\end{table}

\paragraph{Alignment ablation.}
Starting from the base model (row 1 of \cref{tab:abl_components}), the grounding alignment loss (GND) contributes the largest improvement, adding 5.6 recall and 2.6 AP50. This is expected: GND is the only term that binds each object caption to the concept the spatial decoder grounds, and without it the two streams drift apart. ROI enrichment (ROI) adds 1.6 CIDEr and 2.9 recall by feeding region evidence back into the concept representations. Concept cross attention (CCA) contributes a further 1.2 CIDEr and 2.3 recall. Caption metrics improve steadily along the way, from 42.9 to 47.5 CIDEr, so better concepts help generation and not only localisation.\looseness=-1

\paragraph{Concept bottleneck layer.}
Writing the mentions directly from the concept cross-attention output, without $f_{\mathrm{CBL}}$ (\emph{Ours w/o CBL}), lowers recall from 58.4 to 52.4, AP50 from 32.1 to 29.0 and CIDEr from 47.5 to 45.6, below the $+$ROI row on every metric: without the bottleneck nothing ties a mention to the concept whose mask grounds it. Every step of the ablation is significant on recall, and only CCA's METEOR gain is not (see supplement).\looseness=-1

\vspace{-2mm}
\section{Conclusion}
\label{sec:conclusion}

We proposed \taskshortname, a concept bottleneck architecture for grounded captioning in which the representation that locates an object is the representation that describes it.
Learnable concept tokens placed after the task prompt and the visual tokens are shaped by causal attention into object-centric representations, grounded by a DETR-style decoder, enriched with region features pooled from their own predicted masks, and then routed into generation, so that each object caption is written from an activation-weighted combination of concepts.
A grounding alignment loss ties both streams to a single Hungarian assignment, and the ablations showed the two improving together rather than trading off.
Across all four tasks and six benchmarks \taskshortname improved over prior grounded MLLMs, with the gains concentrated in grounding and the largest margin on mask recall.
Because every object mention is written through a concept, the concepts can be inspected and edited: removing or replacing one changes the mention it writes and leaves the rest of the caption intact.
We also introduced VL-Assoc, which asks whether a model's own linkage between the objects it segments and the words it writes about them holds up under independent inspection, without any ground-truth annotation.
Extending the bottleneck to attributes and relations outside the mentions is a natural next step.\looseness=-1

\clearpage
\section*{Acknowledgements}

We thank Sayan Nag for active discussions throughout this project, and for the feedback that helped shape the ideas presented here.
\section*{LLM Usage Statement}

We used ChatGPT, Claude, and Gemini to assist with language editing, grammar correction, and improving clarity across all sections of the paper. All AI-assisted text was subsequently reviewed and refined by the authors. These tools also assisted with code development and selected parts of dataset generation and evaluation, as detailed in the respective sections. Research ideation, figure creation, and experimental analysis were performed by the authors, and all reported experimental results were obtained using our proposed method and baselines. For the VL-Assoc evaluation, Gemini 3.6 Flash is used as the judge model.

{
    \small
    \bibliographystyle{ieeenat_fullname}
    \bibliography{bib/longstrings, bib/references}
}

\fi

\clearpage
\setcounter{page}{1}
\maketitlesupplementary
\appendix
\section{VL-Assoc: definition and validation}
\label{sec:appendix_vlassoc}

This section gives the definition sketched in \cref{sec:vlassoc} in full, and reports the checks we ran on it.

\paragraph{Definition.}
For one image, the model produces a set of masks and a caption containing $N$ object descriptions.
Each mask $m$ carries the set $M_m$ of descriptions the model itself links to it, read from the segmentation-token positions in its caption.
An independent MLLM judge is shown the image, the same image with only $m$ highlighted, and the numbered list of all $N$ descriptions, and returns the set $J_m$ it believes describes the highlighted region.
With $t = |J_m \cap M_m|$, we take $M_m$ as the prediction and the judge's $J_m$ as the reference, so the precision and recall for that mask are $t/|M_m|$ and $t/|J_m|$: the fraction of the model's links that the judge confirms, and the fraction of the judge's set that the model recovered.

\paragraph{Chance correction.}
The pool size $N$ is a property of the model being evaluated rather than of the benchmark, so a model that names many objects faces a strictly harder per-mask selection problem than a terse one at equal linking ability.
Treating the two sets as independent draws from the $N$ candidates gives $e = |J_m|\,|M_m| / N$ expected hits under chance, which we subtract before rescaling to a ceiling of $1$:
\begin{equation}
    \mathrm{P}^{\mathrm{adj}}_m = \frac{t - e}{|M_m| - e},
    \qquad
    \mathrm{R}^{\mathrm{adj}}_m = \frac{t - e}{|J_m| - e}.
    \label{eq:vlassoc_adj}
\end{equation}
A value of $0$ means no better than guessing from a pool of that size and $1$ means perfect.
The correction is negligible when $N$ is large relative to $|J_m|$ and $|M_m|$, and grows as $N$ shrinks, which is the direction needed: it is the terse model, whose small pool makes each choice easy, whose raw score needs discounting.
When a denominator vanishes we fall back to the raw score for that mask.

\paragraph{Aggregation.}
Per-mask scores are averaged within an image, and those image scores are then averaged across the dataset, so that an image with unusually many masks does not dominate.
Empty masks, kept by the upstream segmentation to preserve index alignment, are dropped before evaluation, since there is nothing to show the judge.
Association is measured only over masks the model linked to something.

\paragraph{What VL-Assoc reports.}
VL-Assoc is the pair $(\mathrm{P}^{\mathrm{adj}}, \mathrm{R}^{\mathrm{adj}})$ after aggregation, and both are reported wherever the metric appears (\cref{tab:vlassoc,tab:vlassoc_judges}).
We do not collapse them into one number, because they penalise opposite behaviours: $\mathrm{P}^{\mathrm{adj}}$ falls when a model links a region to more descriptions than belong to it, $\mathrm{R}^{\mathrm{adj}}$ when it links to fewer.
The chance correction removes the advantage of a small pool, not this asymmetry.

\paragraph{Validation.}
VL-Assoc is only useful if it tracks what a person would say, and if it does not depend on the particular judge.
We check both.
For the first, we replace the judge with human annotators on a subset of 20 images, containing 52 masks in total, under the same protocol and measure how often the two agree; the human and the Gemini judge select the same set of descriptions for 96.2\% of masks.
The second check repeats the whole evaluation with two further open-weight judges (\cref{tab:vlassoc_judges}).
Absolute scores drop on the open-weight judges, by at most 1.1 points under Gemma-4 and at most 2.1 under Qwen3.8, and by comparable amounts on P\textsuperscript{adj} and R\textsuperscript{adj}, but the ranking of models is unchanged and the margin between \taskshortname{} and the strongest baseline survives in every case.

\begin{table}[!htb]
\centering
\footnotesize
\tabcolsep=0.09cm
\caption{\textbf{VL-Assoc is stable across judges.} P\textsuperscript{adj}/R\textsuperscript{adj} on the same 100 GranDf test images under three judge models. The first row is the judge used throughout the paper.}
\label{tab:vlassoc_judges}
\vspace{-3mm}
\begin{tabular}{lcccc}
\toprule
Judge & Kosmos-2 & GLaMM & Sa2VA & Ours \\
\midrule
Gemini 3.6 Flash & 83.6/85.7 & 86.7/88.1 & 90.0/89.2 & \textbf{94.8/96.5} \\
Gemma-4 31B      & 82.8/84.9 & 85.8/87.2 & 89.3/88.6 & \textbf{93.7/95.4} \\
Qwen3.8 27B      & 81.5/83.6 & 85.0/86.4 & 88.6/87.9 & \textbf{93.0/94.7} \\
\bottomrule
\end{tabular}
\vspace{-2mm}
\end{table}

\paragraph{Matched number of objects.}
Since \taskshortname{} names more objects than GLaMM, we also compare the two on the 27\% of test images where GLaMM names at least as many objects as \taskshortname{}. GLaMM then drops to 83.9 P\textsuperscript{adj} and 85.0 R\textsuperscript{adj}, while \taskshortname{} holds at 94.1 and 95.7, so the gap is not a side effect of naming more objects.

\paragraph{Judge prompt.}
The judge is queried once per mask at temperature $0$, with two images attached: the unmodified photograph and the same photograph with a single mask overlaid.
Showing both matters, since the overlay tints the region and colour attributes have to be read off the unmodified photograph.
The list in \texttt{\{text\_prompts\_json\}} is the model's own caption split at its object mentions, ordered as written, so the numbering carries no signal about the target.
\Cref{fig:judge_prompt} gives the prompt verbatim; it is identical for every model and every judge.

\begin{figure}[!htb]
\centering
\setlength{\fboxsep}{6pt}
\noindent\fbox{%
\begin{minipage}{0.90\columnwidth}
\ttfamily\scriptsize\raggedright
You are given two images:\\[2pt]
1. The ORIGINAL image (first image) - the unmodified photograph\\
2. The ANNOTATED image (second image) - the same image with a SINGLE segmentation mask highlighted\\[4pt]
In the annotated image, exactly one object/region is highlighted with a semi-transparent color overlay and a numbered bounding box around it. This is the target region you need to identify.\\[4pt]
Use the original image to see the true colors and details, and use the annotated image to identify which region is highlighted.\\[4pt]
Below is a numbered list of text descriptions:\\
\{text\_prompts\_json\}\\[4pt]
Given the highlighted mask in the annotated image, identify which text description(s) correctly describe the highlighted region. Return ONLY a JSON list of the matching description numbers (integers). If no description matches, return an empty list [].\\[4pt]
Respond with ONLY a JSON list of integers, nothing else.
\end{minipage}}
\caption{\textbf{The VL-Assoc judge prompt}, verbatim. The returned indices form $J_m$; the model's claimed set $M_m$ is never shown to the judge.}
\label{fig:judge_prompt}
\end{figure}

\section{Qualitative results}
\label{sec:appendix_qualitative}

\begin{figure*}[t]
  \centering
  \begin{subfigure}[t]{0.322\textwidth}
    \includegraphics[width=\linewidth]{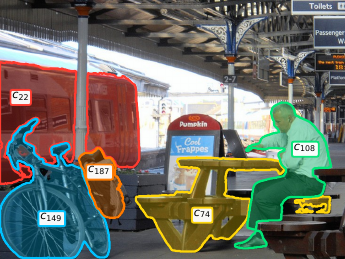}
    \caption{A \cba{red train} waits at a covered station platform. A \cbb{bicycle} leans against a pillar with a \cbe{brown backpack} propped on it, and a \cbd{seated traveller} eats at a \cbc{wooden picnic bench} further along the platform.}
  \end{subfigure}
  \hfill
  \begin{subfigure}[t]{0.322\textwidth}
    \includegraphics[width=\linewidth]{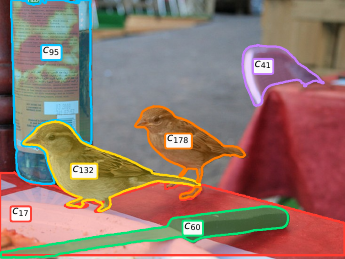}
    \caption{A \cbc{sparrow} perches on the edge of a \cba{red caf\'e table} while a \cbe{second sparrow} stands behind it. A \cbb{clear plastic bottle} rises behind them, a \cbd{table knife} lies across the surface, and a \cbf{maroon chair} stands in the background.}
  \end{subfigure}
  \hfill
  \begin{subfigure}[t]{0.322\textwidth}
    \includegraphics[width=\linewidth]{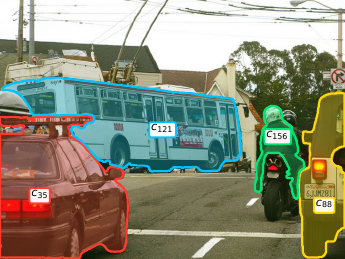}
    \caption{A \cbb{pale blue trolley bus} crosses an intersection ahead of a \cba{dark red car} waiting at the near corner. A \cbd{motorcyclist in a green jacket and helmet} rides between them, and a \cbc{truck} is parked at the right edge of the road.}
  \end{subfigure}
  \caption{\textbf{Grounded captions produced by \taskshortname{}, 1 of 3.} Each coloured mask is the region predicted by one concept token, labelled with that token's index; the object mention written from that same token is shown in the matching colour. Only object mentions are routed through the bottleneck, which is why articles, verbs and relations outside the mentions carry no colour.}
  \label{fig:qual1}
\end{figure*}

\begin{figure*}[t]
  \centering
  \begin{subfigure}[t]{0.322\textwidth}
    \includegraphics[width=\linewidth]{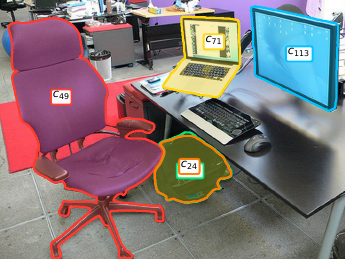}
    \caption{A \cba{maroon office chair on castors} is pulled up to a desk, with a \cbe{backpack} and a \cbd{handbag} left on its seat. An \cbc{open silver laptop} sits beside a keyboard, and a \cbb{widescreen monitor} stands at the back of the desk.}
  \end{subfigure}
  \hfill
  \begin{subfigure}[t]{0.322\textwidth}
    \includegraphics[width=\linewidth]{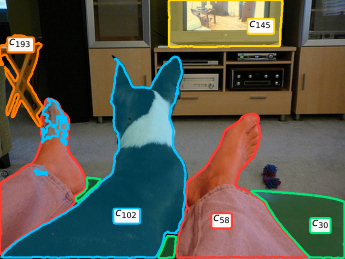}
    \caption{A \cbb{black and white dog with pointed ears} sits upright on a \cbd{green couch} facing a \cbc{television}, seen over the outstretched \cba{legs of a person} lying on the same couch. A \cbe{wooden folding table} stands at the left edge of the room.}
  \end{subfigure}
  \hfill
  \begin{subfigure}[t]{0.322\textwidth}
    \includegraphics[width=\linewidth]{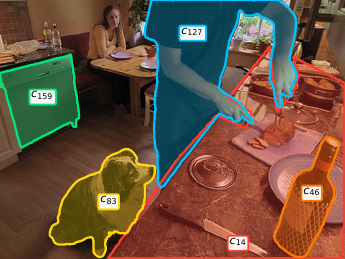}
    \caption{A \cbb{person in a dark top} leans across a \cba{long table under a red cloth} in a kitchen, reaching for a \cbe{textured glass bottle} at its edge. A \cbc{golden retriever} sits on the floor beside the table, and a \cbd{white oven} is built into the counter at the left.}
  \end{subfigure}
  \caption{\textbf{Grounded captions, 2 of 3.} Concept indices are assigned per input, so the same object category is carried by different tokens in different images.}
  \label{fig:qual2}
\end{figure*}

\begin{figure*}[t]
  \centering
  \begin{subfigure}[t]{0.322\textwidth}
    \includegraphics[width=\linewidth]{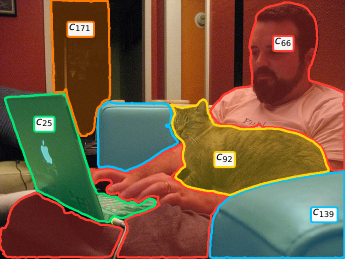}
    \caption{A \cba{bearded man in a white t-shirt} works on an \cbd{open silver laptop} while a \cbc{ginger tabby cat} lies stretched across his lap. He sits on a \cbb{teal couch}, and a \cbe{refrigerator} is visible through the doorway behind him.}
  \end{subfigure}
  \hfill
  \begin{subfigure}[t]{0.322\textwidth}
    \includegraphics[width=\linewidth]{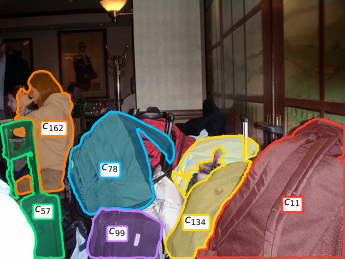}
    \caption{Luggage is piled in a hotel lobby. A \cba{large maroon hiking pack} lies on its side at the right, beside a \cbb{blue backpack} and a \cbc{yellow holdall} propped against it. A \cbd{green upright suitcase} and a \cbf{smaller purple case} stand at the left, where a \cbe{person in a tan jacket} waits.}
  \end{subfigure}
  \hfill
  \begin{subfigure}[t]{0.322\textwidth}
    \includegraphics[width=\linewidth]{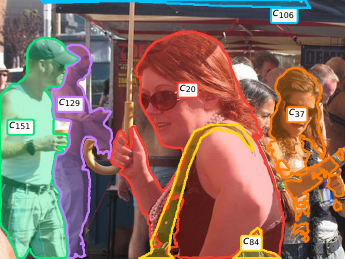}
    \caption{A \cba{woman in sunglasses with red hair} stands in a crowded street market, a \cbc{shoulder bag} slung across her. A \cbd{man in a cap holding a drink} passes on the left beside \cbf{another shopper}, a \cbe{woman with long hair} browses at the right, and a striped \cbb{awning} stretches overhead.}
  \end{subfigure}
  \caption{\textbf{Grounded captions, 3 of 3.} Repeated categories in one scene are held by separate tokens, each with its own mask, and crowded scenes of this kind are the hardest setting for the assignment.}
  \label{fig:qual3}
\end{figure*}

\Cref{fig:qual1,fig:qual2,fig:qual3} show nine grounded captions together with the concept token behind every object mention.
The index printed on each mask is the position of that token in the bottleneck.
The same token produced the mask and wrote the words shown in the matching colour, so the correspondence is read off the model rather than recovered afterwards.
Two properties of the bottleneck show up across the set.
Indices are not tied to categories: a person is carried by $c_{108}$ in one image and by $c_{20}$ in another, since a token specialises to whatever the current image contains rather than to a fixed class.
When a scene repeats a category, each instance is held by a separate token, as with the two sparrows in \cref{fig:qual1} and the four people in \cref{fig:qual3}.

\section{Steering through the concept scores}
\label{sec:appendix_steering}

\begin{figure*}[t]
  \centering
  \newcommand{\steerrow}[3]{%
    \begin{minipage}[c]{0.47\textwidth}
      \includegraphics[width=\linewidth]{#1}%
      \llap{\raisebox{0pt}[0pt][0pt]{\setlength{\fboxsep}{0pt}\colorbox{white}{\makebox[0.27\linewidth][c]{\rule{0pt}{7.4pt}\sffamily\fontsize{6.2}{7}\selectfont mean activation}}}\hspace*{0.03\linewidth}}
    \end{minipage}\hfill
    \begin{minipage}[c]{0.505\textwidth}
      \small
      \textit{Original.} #2\\[4pt]
      #3
    \end{minipage}}
  \steerrow{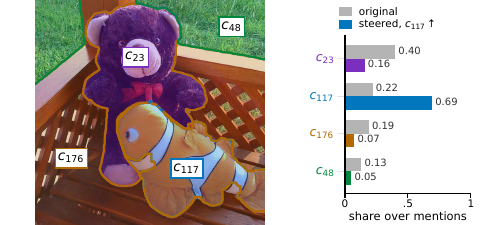}
    {A \cbf{dark brown teddy bear with a cream muzzle and a red bow} sits on a \cbc{wooden bench} with a lattice back, next to an \cbb{orange clownfish toy}. \cbd{Green grass} grows behind the bench.}
    {\textit{Steered, \textcolor{cbB}{$c_{117}$}$\uparrow$.} An \cbb{orange clownfish plush with three white stripes edged in black, a large round eye and ridged fins} lies on a \cbc{wooden bench} with a lattice back, propped against a \cbf{dark brown teddy bear with a cream muzzle and a red bow}. \cbd{Green grass} grows behind the bench.}
  \\[8pt]
  \steerrow{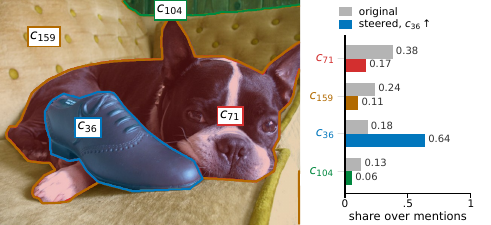}
    {A \cba{black and white Boston terrier with a white blaze and a white paw} lies on a \cbc{beige tufted couch with yellow buttons}, its head beside a \cbb{maroon shoe}. A \cbd{wooden wall} shows above the couch.}
    {\textit{Steered, \textcolor{cbB}{$c_{36}$}$\uparrow$.} A \cbb{maroon shoe with moulded laces, a row of punched dots across the toe and a low black heel} lies in front of a \cba{black and white Boston terrier with a white blaze and a white paw}, whose muzzle touches its toe. The dog lies on a \cbc{beige tufted couch with yellow buttons}, and a \cbd{wooden wall} shows above the couch.}
  \\[8pt]
  \steerrow{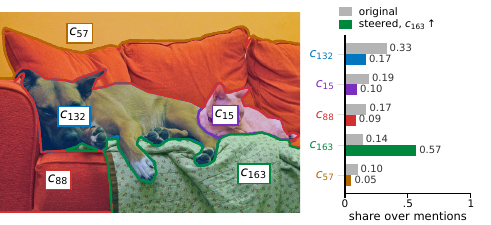}
    {A \cbb{tan dog with a dark muzzle and a white front paw} lies with its head by the arm of an \cba{orange couch}, and a \cbf{white and orange cat} sleeps with its eyes closed against its side. A \cbd{floral blanket} covers the seat, and the couch stands against a \cbc{yellow wall}.}
    {\textit{Steered, \textcolor{cbD}{$c_{163}$}$\uparrow$.} A \cbd{pale quilted blanket printed with small pink rosebuds and green leaves, rumpled under the dog's paws and hanging over the front of the seat} covers an \cba{orange couch}. A \cbb{tan dog with a dark muzzle and a white front paw} lies with its head by the arm, and a \cbf{white and orange cat} sleeps with its eyes closed against its side. The couch stands against a \cbc{yellow wall}.}
  \caption{\textbf{Steering \taskshortname{} through its concept scores.} Each row shows the masks predicted by the concept tokens and, for every concept the caption draws on, its mean activation over the object-mention positions, before the steering factor is applied, in the original (grey) and the steered (colour) caption. The steered concept ranks second (top), third (middle) and fourth (bottom) in the original caption. \emph{Original} is the caption the model writes; \emph{Steered} is the caption written after the activation of the marked concept is multiplied by 8 at the object-mention positions. The steered object moves to the start of the caption and gains detail that is visible in the image, while the other objects keep their concepts and most of their wording.}
  \label{fig:steering}
\end{figure*}

Raising the score of a single concept at inference makes the caption say more about the object that concept grounds, even when the concept was not the strongest one in the original caption (\cref{fig:steering}).
We steer only at the object-mention positions: the activation $w_{t,k}$ of the chosen concept $c_k$ is multiplied by a factor of 8 before the mixture of \cref{eq:cbl_hidden}, while all other activations, the text path and the predicted masks are left unchanged.
The bars report, for each concept, its activation $w_{t,k}$ averaged over all object-mention positions of the caption, read before the steering factor is applied.
In the three examples the steered concept ranks second, third and fourth in the original caption, with a mean activation between 0.14 and 0.22.
After steering it has the largest activation, between 0.57 and 0.69, while the activations of the other concepts fall, since fewer of the mention tokens now describe their objects.
The caption then names the object of $c_k$ first and describes it with attributes the original caption left out, such as the stripes, eye and fins of the clownfish or the moulded laces and black heel of the shoe.
The other mentions keep their concepts and most of their wording, so the change stays with the object whose mask $c_k$ predicts.
Region captioning in the main paper uses the same intervention with the region given as input: at every object-mention position, the concept whose predicted box best overlaps the input box is given 90\% of the weight, and the model's own activations share the remaining 10\%.

\begin{figure*}[t]
  \centering
  \newcommand{\mixcol}[4]{%
    \begin{minipage}[t]{0.322\textwidth}
      \includegraphics[width=\linewidth]{#1}\\[2pt]
      \scriptsize\raggedright
      \textit{Original.} #2\\[2pt]
      \textit{#3.} #4
    \end{minipage}}
  \mixcol{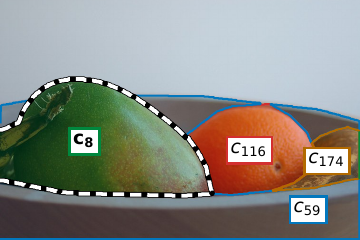}
    {A \cbb{light brown wooden bowl} holds a \cbd{green mango with a red blush}, a \cba{round bright orange with a small navel}, and a partly hidden \cbc{ripe speckled banana}. The fruit sits against a plain pale gray wall.}
    {Mixed, \textcolor{cbD}{$c_{8}$} $0.03{\to}0.40$ in the orange mention}
    {A \cbb{light brown wooden bowl} holds a \cbd{green mango with a red blush}, a \cba{round orange with a green and red blush}, and a partly hidden \cbc{ripe speckled banana}. The fruit sits against a plain pale gray wall.}\hfill
  \mixcol{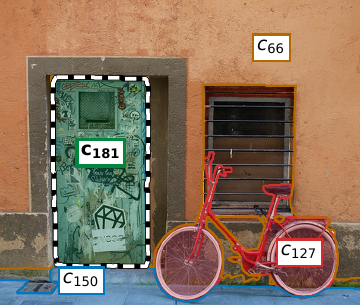}
    {A \cba{bright red bicycle with white tires} leans against a \cbc{textured orange wall} beneath a barred window. To its left is a \cbd{weathered door covered in stickers and graffiti}, set in a gray stone frame.}
    {Mixed, \textcolor{cbD}{$c_{181}$} $0.04{\to}0.40$ in the bicycle mention}
    {A \cba{weathered gray-green bicycle covered in stickers} leans against a \cbc{textured orange wall} beneath a barred window. To its left is a \cbd{weathered door covered in stickers and graffiti}, set in a gray stone frame.}\hfill
  \mixcol{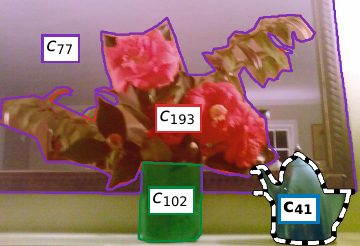}
    {\cba{Large pink flowers with layered petals and glossy green leaves} rise from a \cbd{green glass vase} on a white mantelpiece. Beside it stands a \cbb{shiny silver teapot}, in front of a \cbf{large mirror with an ornate gold frame}.}
    {Mixed, \textcolor{cbB}{$c_{41}$} $0.02{\to}0.40$ in the vase mention}
    {\cba{Large pink flowers with layered petals and glossy green leaves} rise from a \cbd{shiny silver cylindrical vase} on a white mantelpiece. Beside it stands a \cbb{shiny silver teapot}, in front of a \cbf{large mirror with an ornate gold frame}.}
  \caption{\textbf{Mixing two concepts in one mention.} The activation of the outlined concept is raised to 0.40 while the mention of another object is written, and that mention takes on attributes of the outlined object.}
  \label{fig:mixing}
\end{figure*}

\paragraph{Mixing two concepts.}
Steering can also go wrong in a useful way.
If, while the mention of one object is written, the activation of another object's concept is raised to 0.40, the mention blends the two objects (\cref{fig:mixing}).
The orange takes on the green and red blush of the mango, the bicycle takes on the stickers and weathered gray of the door, and the vase becomes silver like the teapot, while the rest of the caption is unchanged.
This is the behaviour a bottleneck should show: the words of a mention follow the concepts it is written from, including when those concepts are wrong.

\section{Removing and replacing concepts}
\label{sec:appendix_editing}
\begin{figure*}[t]
  \centering
  \newcommand{\editcol}[4]{%
    \begin{minipage}[t]{0.322\textwidth}
      \includegraphics[width=\linewidth]{#1}\\[2pt]
      \scriptsize\raggedright
      \textit{Original.} #2\\[2pt]
      \textit{#3.} #4
    \end{minipage}}
  \editcol{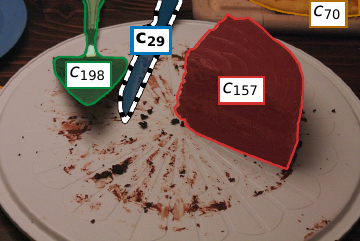}
    {A \cba{thick slice of dark chocolate cake} sits on a white plate covered in crumbs and smears. Beside it lie a \cbb{metal knife with a black handle} and a \cbd{metal cake server}, with a \cbc{pizza} just visible at the top.}
    {Remove \textcolor{cbB}{$c_{29}$}}
    {A \cba{thick slice of dark chocolate cake} sits on a white plate covered in crumbs and smears. Beside it lies a \cbd{metal cake server}, with a \cbc{pizza} just visible at the top.}\hfill
  \editcol{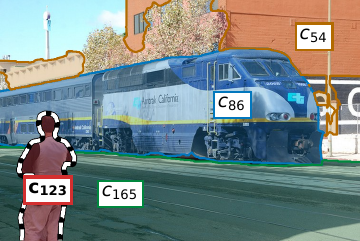}
    {A \cbb{blue, white and yellow Amtrak California train} stands on the tracks in front of a \cbc{red brick building}. A \cba{man in a gray vest and light pants} waits on the \cbd{paved road} beside it, watching the locomotive.}
    {Remove \textcolor{cbA}{$c_{123}$}}
    {A \cbb{blue, white and yellow Amtrak California train} stands on the tracks in front of a \cbc{red brick building}. The \cbd{paved road} beside it is crossed by rails and lit by afternoon sun.}\hfill
  \editcol{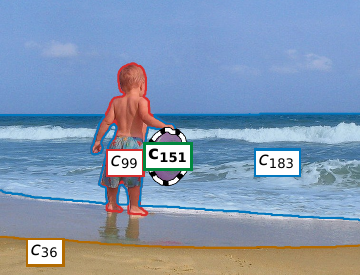}
    {A \cba{young child in blue patterned swim trunks} stands at the water's edge on the \cbc{wet sandy shore}, holding a \cbd{large pink frisbee} at his side. He gazes out at the \cbb{ocean}, where white waves roll in.}
    {Remove \textcolor{cbD}{$c_{151}$}}
    {A \cba{young child in blue patterned swim trunks} stands at the water's edge on the \cbc{wet sandy shore}, with his back to the camera. He gazes out at the \cbb{ocean}, where white waves roll in.}
  \caption{\textbf{Removing a concept.} The removed concept is outlined in white; its activation is set to zero at every object-mention position. The mention of its object disappears from the caption, and every other mention keeps its wording.}
  \label{fig:remove}
\end{figure*}

\begin{figure*}[t]
  \centering
  \newcommand{\editcol}[4]{%
    \begin{minipage}[t]{0.322\textwidth}
      \includegraphics[width=\linewidth]{#1}\\[2pt]
      \scriptsize\raggedright
      \textit{Original.} #2\\[2pt]
      \textit{#3.} #4
    \end{minipage}}
  \editcol{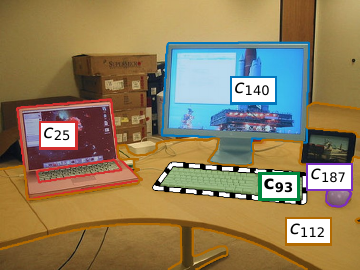}
    {A \cba{silver laptop showing a space-themed wallpaper} and a \cbb{large monitor showing a shuttle launch} share a \cbc{curved light wooden desk}. Closer to the edge of the desk lies a \cbd{white full-sized keyboard}.}
    {Replace \textcolor{cbD}{$c_{93}$}${\to}$\textcolor{cbF}{$c_{187}$}}
    {A \cba{silver laptop showing a space-themed wallpaper} and a \cbb{large monitor showing a shuttle launch} share a \cbc{curved light wooden desk}. Closer to the edge of the desk lies a \cbf{small white computer mouse}.}\hfill
  \editcol{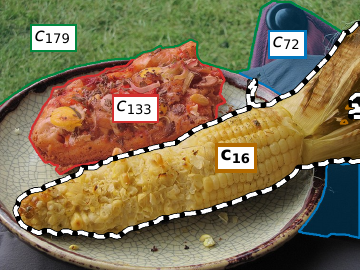}
    {A \cba{toasted open-faced sandwich topped with peppers and herbs} sits on a speckled plate next to a \cbc{grilled ear of corn with its husk pulled back}. The meal is enjoyed outdoors, with \cbd{green grass} in the background.}
    {Replace \textcolor{cbC}{$c_{16}$}${\to}$\textcolor{cbB}{$c_{72}$}}
    {A \cba{toasted open-faced sandwich topped with peppers and herbs} sits on a speckled plate in front of a \cbb{red folding chair with a round black knob}. The meal is enjoyed outdoors, with \cbd{green grass} in the background.}\hfill
  \editcol{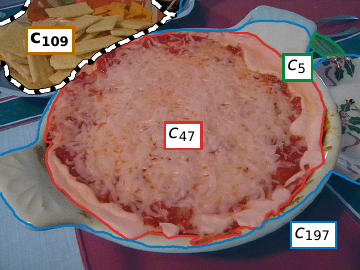}
    {A \cba{freshly baked cheese pizza} fills a white ceramic baking dish with curved handles. Behind it, a small plate is piled with \cbc{rectangular golden crackers}, and a \cbd{metal spoon} rests at the far edge.}
    {Replace \textcolor{cbC}{$c_{109}$}${\to}$\textcolor{cbB}{$c_{197}$}}
    {A \cba{freshly baked cheese pizza} fills a white ceramic baking dish with curved handles. Underneath it lies a \cbb{red placemat with a green and white festive pattern}, and a \cbd{metal spoon} rests at the far edge.}
  \caption{\textbf{Replacing a concept.} The replaced concept $c_k$ is outlined in white, and its activation is moved to the concept $c_j$ of another object. The mention now describes that object with its own attributes, and every other mention keeps its wording.}
  \label{fig:replace}
\end{figure*}

If each object mention is written from its concept, editing that concept should change the mention and leave the rest of the caption alone.
We test two edits, applied at the object-mention positions only, with the text path and the predicted masks left unchanged.
\emph{Removing} $c_k$ sets its activation to zero (\cref{fig:remove}), and \emph{replacing} $c_k$ by $c_j$ moves its activation to the concept of another object in the image (\cref{fig:replace}).
After a removal the mention of the object disappears and the caption is planned without it, while the other mentions keep their wording.
After a replacement the phrase describes the new object, with that object's own attributes.
We measure both edits on 500 GranDf validation images, editing one concept per image chosen at random among those the caption uses.
To decide whether a removal succeeded, the VL-Assoc judge (\cref{sec:appendix_vlassoc}) is shown the image with the mask of $c_k$ highlighted and the list of mentions in the edited caption, and asked which of them describe that region; the removal counts as successful when the judge returns none.
For a replacement, the judge is shown the mask of $c_j$ instead, and the edit counts as successful when it selects the edited mention.
The object of $c_k$ is gone from the caption in 86.4\% of the removals, and the replaced mention matches the mask of $c_j$ in 81.0\% of the replacements.
An edit only takes effect when the concept carries weight in the mention: raising a concept whose activation is below 0.05 changes the target phrase in 7.9\% of cases, against 86.2\% for a concept already among the three largest.
Pushing a second concept into a mention instead mixes the two objects in one phrase (\cref{fig:mixing}).

\section{Implementation details}
\label{sec:appendix_impl}

\Cref{tab:impl_appendix} lists the full training configuration for \taskshortname{}.
For GQA we follow the standard protocol~\citep{hudson2019gqa}: the model answers each question with a single word or phrase, decoded greedily, and accuracy is the exact-match rate on the test-dev balanced split.

\begin{table}[!htb]
\centering
\footnotesize
\tabcolsep=0.12cm
\caption{Full training configuration for \taskshortname{}. Where a value changes between the pre-training and the full-data stage, both are given.}
\label{tab:impl_appendix}
\vspace{-3mm}
\begin{tabular}{ll}
\toprule
Setting & Value \\
\midrule
\multicolumn{2}{l}{\emph{Architecture}} \\
Base MLLM & Qwen2.5-VL-3B-Instruct~\cite{Qwen2.5-VL} \\
Spatial encoder $\mathrm{SpatialEnc}$ & SAM~3 image encoder~\cite{carion2026sam} \\
Concept tokens ($K$) & 200 \\
ROI enrichment $\lambda$ & 0.5 \\
\midrule
\multicolumn{2}{l}{\emph{Loss weights, \cref{eq:total_loss}}} \\
$\lambda_{\mathrm{CE}}$ & 1.0 \\
$\lambda_{\mathrm{box}}$ & 1.0 \\
\quad $\ell_1$ term & 5.0 \\
\quad GIoU term & 2.0 \\
$\lambda_{\mathrm{mask}}$ & 1.0 \\
\quad focal term (pre-train / full data) & 200 / 100 \\
\quad dice term (pre-train / full data) & 10 / 5 \\
$\lambda_{\mathrm{gnd}}$ & 4.0 \\
\midrule
\multicolumn{2}{l}{\emph{Trainable parameters}} \\
LoRA rank & 64 \\
LoRA target modules & \makecell[l]{\texttt{q,k,v,o\_proj},\\ \texttt{gate,up,down\_proj}} \\
Trained outside LoRA & \makecell[l]{concept token embeddings,\\ concept-to-query projection,\\ concept cross attention,\\ $f_{\mathrm{CBL}}$ and its layer norm,\\ spatial encoder $\mathrm{SpatialEnc}$,\\ spatial decoder} \\
\midrule
\multicolumn{2}{l}{\emph{Optimization}} \\
Learning rate & $5\times10^{-5}$ \\
LR schedule & cosine \\
Warmup ratio & 0.05 \\
Epochs & 5 \\
Batch size (per device) & 5 \\
Gradient accumulation & 6 \\
Effective batch size & 120 \\
Precision & bf16 \\
Gradient checkpointing & enabled \\
Max sequence length & 4096 \\
\midrule
\multicolumn{2}{l}{\emph{Hardware}} \\
GPUs & $4 \times$ L40S \\
\bottomrule
\end{tabular}
\vspace{-2mm}
\end{table}

\section{Pre-training curriculum}
\label{sec:appendix_curriculum}
\begin{table}[tb]
\centering
\renewcommand{\arraystretch}{0.9}
\small
\tabcolsep=0.12cm
\caption{Effect of the pre-training curriculum on GCG validation.
We pre-train with mask prediction (Mask) and panoptic captioning (PanCap) before the main stage, and compare all four combinations.
The last row is our full curriculum.}
\vspace{-3mm}
\begin{tabular}{cc ccccc}
\toprule
Mask & PanCap & M & C & AP50 & mIoU & Recall \\
\midrule
\xmark & \xmark & 15.8 & 41.2 & 24.6 & 61.9 & 46.3 \\
\cmark & \xmark & 16.2 & 43.8 & 28.7 & 65.1 & 52.8 \\
\xmark & \cmark & 16.7 & 45.6 & 26.9 & 63.5 & 50.1 \\
\rowcolor{SkyBlue!20}
\cmark & \cmark & \textbf{17.1} & \textbf{47.5} & \textbf{32.1} & \textbf{67.9} & \textbf{58.4} \\
\bottomrule
\end{tabular}
\vspace{-3mm}
\label{tab:abl_curriculum}
\end{table}

Training directly on the full objective (row 1 of \cref{tab:abl_curriculum}) costs 12.1 recall and 7.5 AP50 relative to the full curriculum: the spatial decoder and the concept tokens must adapt themselves while the caption loss is already active, and grounding never fully recovers. Mask prediction alone (row 2) restores most of the localisation, with gains of 4.1 AP50 and 6.5 recall over row 1, but caption quality stays low. Panoptic captioning alone (row 3) shows the opposite profile, adding 4.4 CIDEr yet only 2.3 AP50. The two stages are complementary, and the full curriculum (row 4) beats either stage alone on every metric.\looseness=-1

\section{Inference cost}
\label{sec:appendix_efficiency}
\Cref{tab:efficiency} compares the cost of producing one grounded caption on a single L40S GPU, with batch size 1 and bf16 weights, averaged over the GranDf validation set.
The concept tokens add 200 positions to the prefill, and the spatial decoder runs once on them per image, so grounding every object costs little more than writing the caption.
Most of the time is spent generating the caption, which is why the spread across images follows the caption length; the spatial decoder itself takes tens of milliseconds per image~\citep{carion2026sam}.
The concept bottleneck layer is a small map applied at each object-mention position, and its cost does not grow with the number of objects in the image.
\taskshortname{} takes 2.4\,s and 11.6\,GB per image, against 2.3\,s and 10.9\,GB for the Qwen2.5-VL-3B + SAM~3 baseline and 4.7\,s and 17.6\,GB for GLaMM, whose language model is twice as large; it therefore needs about half the time of GLaMM.

\begin{table}[!htb]
\centering
\footnotesize
\tabcolsep=0.08cm
\caption{\textbf{Inference cost} per image on one L40S GPU (batch size 1, bf16), averaged over GranDf validation. Mean\,$\pm$\,standard deviation over images. Time covers prefill, caption generation and mask prediction; Qwen2.5-VL-3B alone writes the caption without masks.}
\label{tab:efficiency}
\vspace{-3mm}
\begin{tabular}{l ccc}
\toprule
Model & Params & Time (s) & Mem.\ (GB) \\
\midrule
Qwen2.5-VL-3B~\cite{Qwen2.5-VL} & 3.8B & 2.1\,$\pm$\,0.5 & \phantom{0}8.4\,$\pm$\,0.3 \\
Qwen2.5-VL-3B + SAM~3~\cite{carion2026sam} & 4.6B & 2.3\,$\pm$\,0.5 & 10.9\,$\pm$\,0.4 \\
GLaMM~\cite{rasheed2024glamm} & 7.7B & 4.7\,$\pm$\,0.9 & 17.6\,$\pm$\,0.5 \\
\midrule
\rowcolor{SkyBlue!20}
\taskshortname{} (Ours) & 4.7B & 2.4\,$\pm$\,0.5 & 11.6\,$\pm$\,0.4 \\
\bottomrule
\end{tabular}
\vspace{-2mm}
\end{table}

\section{Confidence intervals}
\label{sec:appendix_ci}
We report 95\% confidence intervals for the main results, computed with the percentile bootstrap over images: the evaluation set is resampled with replacement 1{,}000 times, every metric is recomputed on each resample, and the interval spans the 2.5th to 97.5th percentiles.
\Cref{tab:ci} gives the half-width of each interval.
On GCG the intervals are narrow compared with the gaps between models: the 16.6-point gain in mask recall over GLaMM (58.4 vs.\ 41.8, \cref{tab:gcg_comparison}) is more than ten times the half-width.
VL-Assoc is computed on 100 images, so its intervals are wider, but the gap between \taskshortname{} and Sa2VA still lies outside both intervals for P\textsuperscript{adj} and R\textsuperscript{adj}.

\begin{table}[!htb]
\centering
\footnotesize
\tabcolsep=0.08cm
\caption{\textbf{95\% bootstrap confidence intervals} (mean\,$\pm$\,half-width, 1{,}000 resamples over images). Top: \taskshortname{} on GCG. Bottom: VL-Assoc on the 100 GranDf test images.}
\label{tab:ci}
\vspace{-3mm}
\begin{tabular}{l ccccc}
\toprule
GCG & M & C & AP50 & mIoU & Recall \\
\midrule
Validation & 17.1\,{\scriptsize$\pm$0.3} & 47.5\,{\scriptsize$\pm$1.4} & 32.1\,{\scriptsize$\pm$1.1} & 67.9\,{\scriptsize$\pm$0.7} & 58.4\,{\scriptsize$\pm$1.2} \\
Test & 16.5\,{\scriptsize$\pm$0.3} & 43.9\,{\scriptsize$\pm$1.5} & 31.4\,{\scriptsize$\pm$1.2} & 68.2\,{\scriptsize$\pm$0.7} & 55.4\,{\scriptsize$\pm$1.3} \\
\bottomrule
\end{tabular}

\vspace{2mm}
\begin{tabular}{l cc}
\toprule
VL-Assoc & P\textsuperscript{adj} & R\textsuperscript{adj} \\
\midrule
Kosmos-2~\cite{peng2023kosmos} & 83.6\,{\scriptsize$\pm$3.1} & 85.7\,{\scriptsize$\pm$2.9} \\
GLaMM~\cite{rasheed2024glamm} & 86.7\,{\scriptsize$\pm$2.8} & 88.1\,{\scriptsize$\pm$2.6} \\
Sa2VA~\cite{yuan2025sa2va} & 90.0\,{\scriptsize$\pm$2.3} & 89.2\,{\scriptsize$\pm$2.4} \\
\taskshortname{} (Ours) & 94.8\,{\scriptsize$\pm$1.6} & 96.5\,{\scriptsize$\pm$1.3} \\
\bottomrule
\end{tabular}
\vspace{-2mm}
\end{table}

\paragraph{Statistical significance.}
To test whether the differences between models are larger than chance, we use a paired approximate randomisation test: for each image, the predictions of the two models are swapped with probability 0.5, the metric difference is recomputed, and the $p$-value is the fraction of 10{,}000 such permutations whose difference is at least as large as the observed one.
Per-image predictions of the baselines come from their released checkpoints.
\Cref{tab:pvalues} reports the comparisons against the prior model that each result is compared with in the main paper and the key steps of the ablation, with $p<0.05$ taken as significant.
The gains in mask recall, AP50 and mIoU on GCG, in VL-Assoc, on seven of the eight Multi-RefCOCO splits and on GQA are all significant.
Four comparisons are not: CIDEr against GLaMM on both GCG splits, where caption quality is on par as stated in the main paper, METEOR against Groma on region captioning, and the 1.4-point gain on Multi-RefCOCOg test(U) (65.0 vs.\ 63.6 cIoU).
In the ablations, every step is significant on recall, and only the 0.3-point METEOR gain from concept cross attention (17.1 vs.\ 16.8) is not.

\begin{table}[!htb]
\centering
\footnotesize
\tabcolsep=0.1cm
\caption{\textbf{Paired significance tests} (approximate randomisation, 10{,}000 permutations). $\Delta$ is the gain of \taskshortname{} or of the later ablation row; \textcolor{gray}{n.s.} marks $p\geq0.05$.}
\label{tab:pvalues}
\vspace{-3mm}
\begin{tabular}{l l r l}
\toprule
Comparison & Metric & $\Delta$ & $p$ \\
\midrule
GCG val vs.\ GLaMM & M & +0.9 & 0.004 \\
 & C & +0.3 & 0.62 \textcolor{gray}{n.s.} \\
 & AP50 & +1.3 & 0.03 \\
 & mIoU & +1.6 & 0.008 \\
 & Recall & +16.6 & $<$0.001 \\
GCG test vs.\ GLaMM & M & +0.7 & 0.02 \\
 & C & +0.4 & 0.55 \textcolor{gray}{n.s.} \\
 & AP50 & +2.2 & 0.01 \\
 & mIoU & +2.6 & $<$0.001 \\
 & Recall & +14.6 & $<$0.001 \\
\midrule
VL-Assoc vs.\ Sa2VA & P\textsuperscript{adj} & +4.8 & $<$0.001 \\
 & R\textsuperscript{adj} & +7.3 & $<$0.001 \\
\midrule
Multi-RefCOCO vs.\ M\textsuperscript{2}SA & val & +2.6 & $<$0.001 \\
 & testA & +1.8 & 0.004 \\
 & testB & +1.7 & 0.006 \\
Multi-RefCOCO+ vs.\ M\textsuperscript{2}SA & val & +1.6 & 0.009 \\
 & testA & +4.9 & $<$0.001 \\
 & testB & +2.4 & $<$0.001 \\
Multi-RefCOCOg vs.\ M\textsuperscript{2}SA & val(U) & +1.8 & 0.007 \\
 & test(U) & +1.4 & 0.06 \textcolor{gray}{n.s.} \\
Region captioning vs.\ Groma & M & +0.5 & 0.09 \textcolor{gray}{n.s.} \\
 & C & +2.4 & 0.01 \\
GQA vs.\ InstructBLIP & Acc. & +2.2 & $<$0.001 \\
\midrule
Ablation: GND vs.\ Base & AP50 & +2.6 & $<$0.001 \\
 & Recall & +5.6 & $<$0.001 \\
Ablation: ROI vs.\ $+$GND & C & +1.6 & 0.02 \\
 & Recall & +2.9 & 0.002 \\
Ablation: CCA vs.\ $+$ROI & M & +0.3 & 0.21 \textcolor{gray}{n.s.} \\
 & C & +1.2 & 0.04 \\
 & Recall & +2.3 & 0.01 \\
Ablation: Ours vs.\ w/o CBL & AP50 & +3.1 & $<$0.001 \\
 & Recall & +6.0 & $<$0.001 \\
\bottomrule
\end{tabular}
\vspace{-2mm}
\end{table}

\section{Qwen2.5-VL baseline}
\label{sec:appendix_qwen}
The Qwen2.5-VL-3B baseline in \cref{tab:gcg_comparison,tab:multiref_table,tab:regioncap} uses the same backbone as \taskshortname{}, without concept tokens and without further training.
We prompt it in its own grounding format, in which a box is written as JSON with absolute pixel coordinates~\citep{Qwen2.5-VL}, with one prompt per task: grounded conversation generation (\cref{fig:qwen_gcg}), multi-referring expression segmentation (\cref{fig:qwen_mref}) and region captioning (\cref{fig:qwen_reg}).

\paragraph{Coordinates.}
Qwen2.5-VL resizes every image so that both sides are multiples of 28 pixels, the patch size of its vision encoder after token merging, and it reads and writes boxes in pixels of this resized image rather than in normalised coordinates.
A 640$\times$428 COCO image, for instance, is seen as 644$\times$420.
We therefore fill \{W\}$\times$\{H\} in each prompt with the resized size, write every input box in that frame, and rescale every returned box to the original resolution before it is used.
The examples in \cref{fig:qwen_gcg,fig:qwen_mref,fig:qwen_reg} use real COCO images, with boxes taken from their annotated masks and expressed in the resized frame.

\paragraph{Decoding and parsing.}
We decode greedily with at most 512 new tokens.
For the two segmentation tasks, the JSON list is parsed from the end of the response, each returned box prompts SAM~3~\citep{carion2026sam}, and the highest-scoring of its masks is taken as the mask of that phrase.
A response whose JSON cannot be parsed, or a box that falls outside the image, yields an empty mask for the phrases concerned.
Placeholders in braces are filled per image, and each prompt is otherwise used unchanged for every image of its benchmark.

\begin{figure}[!htb]
\centering
\setlength{\fboxsep}{6pt}
\noindent\fbox{%
\begin{minipage}{0.92\columnwidth}
\ttfamily\scriptsize\raggedright
\textbf{\textrm{System.}} You are a helpful assistant.\\[4pt]
\textbf{\textrm{User.}} <image> The image is \{W\}$\times$\{H\} pixels. Describe this image in detail in two to four sentences, mentioning every salient object. Then locate every object you mentioned and output a JSON list with one entry per object, in the form \{"bbox\_2d": [x1, y1, x2, y2], "label": "<phrase>"\}, where <phrase> is copied exactly from your description. Coordinates are absolute pixel positions in this image, with the origin (0, 0) at the top-left corner, x increasing to the right and y increasing downwards; (x1, y1) is the top-left corner of the box and (x2, y2) its bottom-right corner.\\[4pt]
\textbf{\textrm{Example output}} (COCO 148620, 504$\times$364).\\
A silver laptop and a large monitor sit on a curved light wooden desk. A white keyboard lies in front of the monitor, with a small white mouse to its right.\\
{}[\{"bbox\_2d": [24, 134, 199, 269], "label": "a silver laptop"\},\\
~\{"bbox\_2d": [227, 57, 432, 223], "label": "a large monitor"\},\\
~\{"bbox\_2d": [0, 139, 504, 364], "label": "a curved light wooden desk"\},\\
~\{"bbox\_2d": [217, 221, 426, 273], "label": "a white keyboard"\},\\
~\{"bbox\_2d": [457, 250, 492, 279], "label": "a small white mouse"\}]
\end{minipage}}
\caption{\textbf{Qwen2.5-VL prompt for grounded conversation generation}. Verbatim, with the example output for one COCO image. The caption is the text before the JSON list; each label is matched to its span in the caption, and its box prompts SAM~3 for the mask of that span.}
\label{fig:qwen_gcg}
\end{figure}

\begin{figure}[!htb]
\centering
\setlength{\fboxsep}{6pt}
\noindent\fbox{%
\begin{minipage}{0.92\columnwidth}
\ttfamily\scriptsize\raggedright
\textbf{\textrm{System.}} You are a helpful assistant.\\[4pt]
\textbf{\textrm{User.}} <image> The image is \{W\}$\times$\{H\} pixels. Locate every object described by the numbered expressions below. Output a JSON list with exactly one entry per expression, in the same order, in the form \{"bbox\_2d": [x1, y1, x2, y2], "label": "<expression>"\}, copying each expression as its label. Coordinates are absolute pixel positions in this image, with the origin (0, 0) at the top-left corner, x increasing to the right and y increasing downwards; (x1, y1) is the top-left corner of the box and (x2, y2) its bottom-right corner.\\
1. \{expression\_1\}\\
2. \{expression\_2\}\\
\ldots\\[4pt]
\textbf{\textrm{Example}} (COCO 133567, 644$\times$420). Expressions: 1. the blue and yellow train; 2. man in a gray vest standing on the road.\\
{}[\{"bbox\_2d": [0, 84, 579, 288], "label": "the blue and yellow train"\},\\
~\{"bbox\_2d": [34, 197, 133, 420], "label": "man in a gray vest standing on the road"\}]
\end{minipage}}
\caption{\textbf{Qwen2.5-VL prompt for multi-referring expression segmentation}. Verbatim, with an example. All expressions of an image are asked in a single query, as in our multi-referring protocol, and an expression with no returned box receives an empty mask.}
\label{fig:qwen_mref}
\end{figure}

\begin{figure}[!htb]
\centering
\setlength{\fboxsep}{6pt}
\noindent\fbox{%
\begin{minipage}{0.92\columnwidth}
\ttfamily\scriptsize\raggedright
\textbf{\textrm{System.}} You are a helpful assistant.\\[4pt]
\textbf{\textrm{User.}} <image> The image is \{W\}$\times$\{H\} pixels. Describe the object inside the region \{"bbox\_2d": [x1, y1, x2, y2]\} in a single short phrase that distinguishes it from the other objects in the image. Coordinates are absolute pixel positions in this image, with the origin (0, 0) at the top-left corner, x increasing to the right and y increasing downwards; (x1, y1) is the top-left corner of the box and (x2, y2) its bottom-right corner. Answer with the phrase only.\\[4pt]
\textbf{\textrm{Example}} (COCO 133567, 644$\times$420). Region [34, 197, 133, 420].\\
a man in a gray vest and light pants standing by the tracks
\end{minipage}}
\caption{\textbf{Qwen2.5-VL prompt for region captioning}. Verbatim, with an example. The input box is given in the same JSON format the model uses for its own outputs, and the returned phrase is scored against the RefCOCOg expression.}
\label{fig:qwen_reg}
\end{figure}

\section{Limitations}
\label{sec:appendix_limitations}

\paragraph{The bottleneck is scoped to object mentions.}
Only the tokens inside object mentions, including any attributes written within them, are routed through the concept bottleneck. Articles, verbs, relations and any attributes stated outside the mentions are generated from the ordinary hidden states without passing through it.
That is what preserves fluency, but it also means our interpretability covers the objects a caption names and not the relations it asserts between them.
Attributes are largely covered by the training data itself: the grounded captions place an object's attributes inside its mention span, as in \texttt{<p>}brown tabby cat\texttt{</p>}, so most of them are written through the bottleneck together with the object they describe.

\paragraph{A concept is an object.}
We define a concept as an object-centric semantic unit, so the model explains \emph{which object} a mention came from, not which attribute of that object drove a particular word.
Attribute-level explanation would need a finer concept vocabulary than the architecture currently supports.

\paragraph{The number of concepts is tied to the spatial decoder.}
Each concept token serves as one object query of the SAM~3 decoder, so $K$ is fixed at the decoder's 200 queries rather than chosen for the task.
This is rarely a constraint in practice: fewer than 0.5\% of the images in the GCG data hold more than 200 objects, and in all other images the tokens beyond the objects present are simply left unassigned.
Changing $K$ would require modifying and retraining the decoder, which we do not do here, so we do not study how grounding quality or interpretability vary with the number of concepts.

\section{Failure cases}
\label{sec:appendix_failures}
\begin{figure*}[t]
  \centering
  \begin{subfigure}[t]{0.322\textwidth}
    \includegraphics[width=\linewidth]{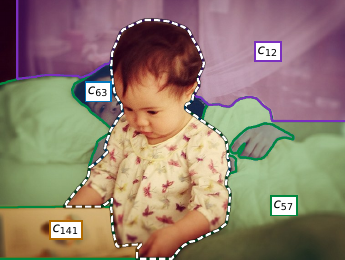}
    \caption{A \cbb{baby in a butterfly-print onesie} sits on a \cbd{bed with white sheets and pillows}, looking down at an open \cbc{picture book} in her lap. A \cbf{sheer white curtain} hangs behind the bed.}
  \end{subfigure}\hfill
  \begin{subfigure}[t]{0.322\textwidth}
    \includegraphics[width=\linewidth]{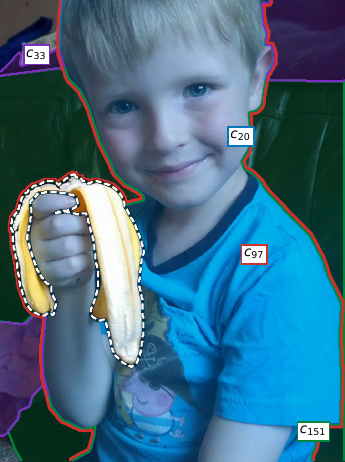}
    \caption{A smiling \cbb{boy in a bright blue T-shirt} holds up a \cba{partially peeled banana} in one hand. He sits in a \cbd{dark leather armchair} with a \cbf{dark green blanket} draped over its back.}
  \end{subfigure}\hfill
  \begin{subfigure}[t]{0.322\textwidth}
    \includegraphics[width=\linewidth]{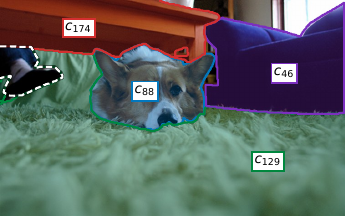}
    \caption{A \cbb{corgi with upright ears} lies with its chin on a \cbd{white shaggy rug}, looking at the camera. A \cbf{dark blue couch} stands behind it, and a \cba{person's foot in a black shoe} rests at the left edge.}
  \end{subfigure}
  \caption{\textbf{Failure cases.} Each mention is coloured as the mask it is linked to, and the white dashed contour marks the object it should have been linked to. (a)~\cbb{baby} is written from $c_{63}$, whose mask covers a narrow strip of the pillows behind her head rather than the baby herself. (b)~\cba{banana} is written from $c_{97}$, whose mask covers the boy together with the banana. (c)~\cba{foot} is written from $c_{174}$, whose mask covers the table above it.}
  \label{fig:failures}
\end{figure*}

\Cref{fig:failures} shows three ways in which \taskshortname{} links an object mention to the wrong mask.
In each case the words are correct and the error lies in the concept they are written from.
The first involves a person against the background: the mention of the baby is written from the concept whose mask covers a narrow strip of the pillows behind her head.
The second involves a small object held by a person: the concept behind the banana predicts a mask over the whole boy, so the banana is never segmented on its own.
The third involves an occluded object: the foot is written from the concept of the table just above it.
All three are cases where two objects overlap or touch, which is where the Hungarian assignment of concepts to objects is least certain during training.

\end{document}